\documentclass[11pt, a4paper, logo]{adobe}

\pdftrailerid{redacted}

\makeatletter
\renewcommand\bibentry[1]{\nocitep{#1}{\frenchspacing\@nameuse{BR@r@#1\@extra@b@citeb}}}
\makeatother

\usepackage{xcolor, soul,todonotes} 
\definecolor{kmycolor}{rgb}{0.858, 0.188, 0.478}

\definecolor{llcolor}{rgb}{0.0, 0.5, 0.5}

\definecolor{yscolor}{rgb}{1.0, 0.6, 0.0}

\definecolor{dxlcolor}{rgb}{0.0, 0.0, 0.0}

\usepackage{kantlipsum, lipsum}
\usepackage{dsfont}

\definecolor{ourred}{HTML}{F19C99}
\definecolor{ourblue}{HTML}{7EA6E0}
\definecolor{plotred}{HTML}{f77189}
\definecolor{plotgreen}{HTML}{33b07a}
\definecolor{plotpurple}{HTML}{cc7af4}
\definecolor{plotmagenta}{HTML}{f565cc}
\definecolor{plotazure}{HTML}{38a9c5}

\definecolor{codegreen}{rgb}{0,0.6,0}
\definecolor{codegray}{rgb}{0.5,0.5,0.5}
\definecolor{codepurple}{rgb}{0.58,0,0.82}
\definecolor{backcolour}{rgb}{0.95,0.95,0.92}

\definecolor{Gray}{gray}{0.92}

\definecolor{stage1}{HTML}{34A853}
\definecolor{stage2}{HTML}{A680B8}
\definecolor{stage3}{HTML}{009999}

\usepackage{listings}

\lstdefinestyle{mystyle}{
    backgroundcolor=\color{backcolour},   
    commentstyle=\color{codegreen},
    keywordstyle=\color{magenta},
    numberstyle=\tiny\color{codegray},
    stringstyle=\color{codepurple},
    basicstyle=\ttfamily\scriptsize,
    breakatwhitespace=false,         
    breaklines=true,                 
    captionpos=b,                    
    keepspaces=true,                 
    numbersep=5pt,                  
    showspaces=false,                
    showstringspaces=false,
    showtabs=false,                  
    tabsize=2,
    frame=none,
    aboveskip=1pt,
    belowskip=1pt,
}
\usepackage[most]{tcolorbox}
\tcbset{greenaccent/.style={
enhanced,
boxrule=0pt,frame hidden,
borderline west={4pt}{0pt}{green!75!black},
top=0pt,bottom=0pt,
colback=green!10!white,
sharp corners}}

\usepackage{colortbl}
\usepackage{float}

\usepackage{multirow}

\usepackage[authoryear, sort&compress, round]{natbib}

\usepackage[utf8]{inputenc} %
\usepackage[T1]{fontenc}    %
\usepackage{hyperref}       %
\hypersetup{
  colorlinks,
  citecolor=blue,
  linkcolor=red,
  urlcolor=blue}
\usepackage{url}            %
\usepackage{booktabs}       %
\usepackage{amsfonts}       %
\usepackage{nicefrac}       %
\usepackage{microtype}      %
\usepackage{wrapfig} %
\usepackage{graphicx} %
\usepackage{soul} %
\usepackage{enumitem}
\usepackage{amssymb,amsmath}
\usepackage{tikz, adjustbox}
\usepackage[most]{tcolorbox}
\usepackage{subcaption}
\usepackage{multirow}
\usepackage{arydshln}
\usepackage{float}
\usepackage[capitalize,noabbrev,nameinlink]{cleveref}
\usepackage{fancyvrb}

\usepackage{tcolorbox}

\usepackage{amsmath,amsfonts,bm}

\def\eqref#1{equation~\ref{#1}}

\def\1{\bm{1}}

\DeclareMathAlphabet{\mathsfit}{\encodingdefault}{\sfdefault}{m}{sl}
\SetMathAlphabet{\mathsfit}{bold}{\encodingdefault}{\sfdefault}{bx}{n}

 \usepackage{amsthm}
\usepackage{algorithm}
\usepackage{algpseudocode}
\usepackage{amsmath}
\usepackage{xcolor} 
\definecolor{darkgreen}{rgb}{0.0, 0.5, 0.0}
\usepackage{enumitem}
\setlist[itemize]{align=parleft,left=0pt..1em}
\usepackage{multirow}
\usepackage{media9} 
\algrenewcommand{\algorithmiccomment}[1]{\textcolor{gray}{\hfill$\triangleright$ #1}}
\usepackage{booktabs}
\usepackage{graphicx}
\usepackage{booktabs}
\usepackage{subcaption}  
\usepackage{wrapfig}
\usepackage{arydshln}
\usepackage{tabularx}
\usepackage{caption}
\usepackage[most]{tcolorbox}
\usepackage{courier} 
\tcbuselibrary{skins}

\theoremstyle{definition}

\usepackage{caption}
\usepackage{soul}

\usepackage{hyperref}

\tcbuselibrary{listingsutf8}
\usepackage{listings}
\usepackage{xcolor}
\UseRawInputEncoding
\definecolor{lavender}{RGB}{242, 242, 255}  
\everymath{\displaystyle} 

\usepackage{graphicx}       
\usepackage{subcaption}     
\usepackage{caption}        
\usepackage{ragged2e}       
\usepackage{tikz}           
\usepackage{amsmath}        
\crefname{algorithm}{Alg.}{Algs.}
\Crefname{algorithm}{Alg.}{Algs.}

\usepackage{ragged2e} 
\definecolor{lightgray}{gray}{0.95}
\definecolor{myblue}{rgb}{0.1,0.1,0.6}

\usepackage{pifont}

\usepackage{bbold}

\usepackage{listings}

\lstdefinestyle{mystyle}{
    backgroundcolor=\color{backcolour},   
    commentstyle=\color{codegreen},
    keywordstyle=\color{magenta},
    numberstyle=\tiny\color{codegray},
    stringstyle=\color{codepurple},
    basicstyle=\ttfamily\scriptsize,
    breakatwhitespace=false,         
    breaklines=true,                 
    captionpos=b,                    
    keepspaces=true,                 
    numbers=left,                    
    numbersep=5pt,                  
    showspaces=false,                
    showstringspaces=false,
    showtabs=false,                  
    tabsize=2,
    frame=none,
    aboveskip=1pt,
    belowskip=1pt,
}
\lstdefinestyle{plainins}{
    backgroundcolor=\color{white},   
    commentstyle=\color{codegreen},
    keywordstyle=\color{magenta},
    numberstyle=\tiny\color{codegray},
    stringstyle=\color{codepurple},
    basicstyle=\ttfamily\scriptsize,
    breakatwhitespace=false,         
    breaklines=true,                 
    captionpos=b,                    
    keepspaces=true,                 
    numbers=none,                    
    numbersep=5pt,                  
    showspaces=false,                
    showstringspaces=false,
    showtabs=false,                  
    tabsize=2,
    aboveskip=0pt,
    belowskip=0pt,
    frame=single
}
\lstdefinestyle{plainexam}{
    backgroundcolor=\color[HTML]{FFFCF3},   
    commentstyle=\color{codegreen},
    keywordstyle=\color{magenta},
    numberstyle=\tiny\color{codegray},
    stringstyle=\color{codepurple},
    basicstyle=\ttfamily\scriptsize,
    breakatwhitespace=false,         
    breaklines=true,                 
    captionpos=b,                    
    keepspaces=true,                 
    numbers=none,                    
    numbersep=5pt,                  
    showspaces=false,                
    showstringspaces=false,
    showtabs=false,                  
    tabsize=2,
    aboveskip=0pt,
    belowskip=0pt
}

\newcommand{\model}{EverMem}
\newcommand{\bench}{Revisit-Bench}

\title{\model{}: Online Updating and Evolving World States for Long Video Generation}

\author{
Yukai Shi$^{1,2*}$~
Xiaohang Zhan$^{2}$~
Soo Ye Kim$^{2}$~
Hyeonho Jeong$^{2}$~
Yao-Chih Lee$^{2}$~\\
Yijun Li$^{2}$~ 
Yan Kang$^{2}$~
Ding Liu$^{2}$~
Zhe Lin$^{2}$~
Heung-Yeung Shum$^{1}$~
Yuqian Zhou$^{2}$~ \\ 
\affiliation{$^1$~Tsinghua University\quad
$^2$~Adobe Research} \\
\authornote{$^*$Work done during internship at Adobe.}
}

\begin{document}

\begin{abstract}
Long-video generation requires a persistent world state, meaning that previously realized changes should be preserved, while ongoing dynamic processes should evolve even when they are not observed. However, maintaining both behaviors is challenging. Previous memory schemes such as keyframe memories entangle subject states within historical observations, while global references lack updates from generated outcomes. In this paper, we introduce \model{}, an online world-state memory framework that integrates observed changes and off-screen evolution for multi-shot long-video generation. Specifically, a graph memory organizes visual references and textual states for characters and scenes, along with their relationships. It is updated online after each new clip is generated, selectively refreshing or retaining these states. Meanwhile, agent-guided auxiliary video rollouts advance the off-screen world while it remains unobserved. Subsequent clips are then conditioned on world states that incorporate both visible states and off-screen evolution. To evaluate this behavior across repeated scene visits, we further introduce Revisit-Bench, comprising 64 narratives and 768 shots. Extensive experiments demonstrate improved cross-scene consistency and state maintenance over other baselines.

\vspace{1em}
\textbf{Project page: \url{https://shiyukai26.github.io/EverMem_page/}}

\end{abstract}

\maketitle

\begin{figure}[h]
    \centering
    \includegraphics[width=0.95\textwidth]{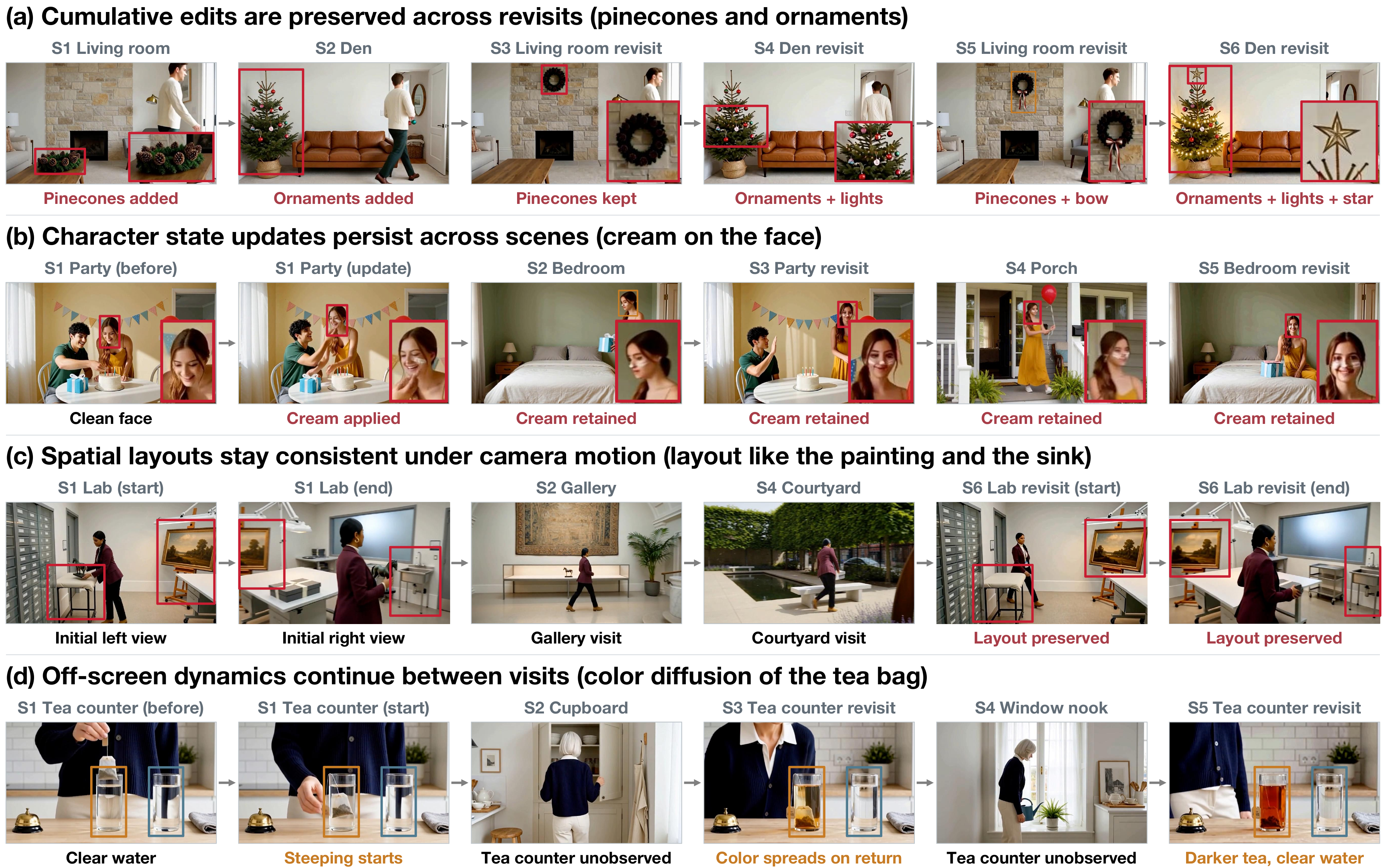} 
    \vspace{-0.5em}
    \caption{\textbf{\model{} provides causally consistent long video generation across scene revisits.} (a) \model{} preserves pinecones and ornaments as new decorations are added. (b) The cream smudge persists as the character moves between rooms. (c) The laboratory retains its layout across camera sweeps and revisits. (d) Tea darkens off-screen while the control glass stays clear.}
    \label{fig:teaser}
    \vspace{-1em}
\end{figure}

\section{Introduction}
\label{sec:intro}

Recent video generation models~\cite{minimaxh3,wan2025wan,seedance2,kling4.0,polyak2024moviegen,hacohen2601ltx,sora} can generate  short but visually compelling clips. However, generating minutes-long videos\citep{an2026onestory,zhang2025storymem,wang2026storyengine,wu2025movieagent} cannot be achieved within one single pass, and when generating it clip by clip manually or by using agents, it requires maintaining a persistent world state across clips. Specifically, previously realized changes should be preserved, while ongoing processes should continue to evolve even when unobserved. These requirements become clearer when the scenes are revisited. For example, when a character returns to a studio, a painting should retain the content added during an earlier visit. When the camera returns to a steeping pot of tea left, its color should become darker. 

\begin{wrapfigure}{r}{0.5\linewidth}
\centering
\vspace{-1em}
\includegraphics[width=\linewidth]{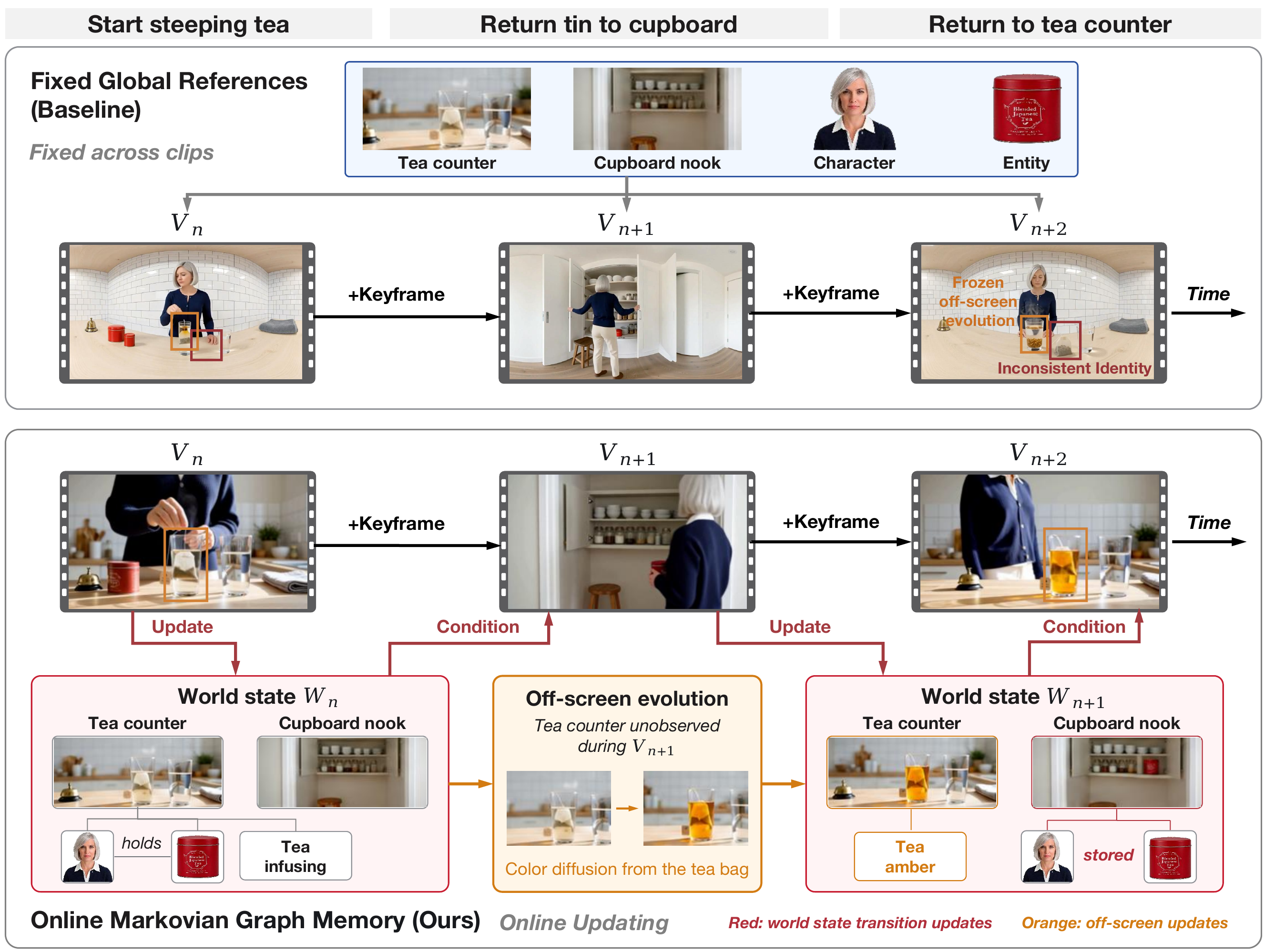} 
\vspace{-1.5em}
\caption{\textbf{Online graph memory for causal video continuity.} Instead of fixed references and keyframe accumulation, we online update world states through observed changes and off-screen evolution to preserve continuity upon revisitation.} 
\label{fig:framework_overview}
\vspace{-1.5em}
\end{wrapfigure}

Agentic frameworks such as MovieAgent~\cite{wu2025movieagent} and StoryEngine~\cite{wang2026storyengine} coordinate multi-shot generation through planning, reference management, and state tracking. Two common memory designs are keyframe-based memories and predefined global references. However, keyframes entangle character and scene states and appearance in the generating history. Global references provide consistent visual anchors but do not incorporate status change of the character or scene. Moreover, neither design alone explicitly captures ongoing off-screen processes. As illustrated in Fig.~\ref{fig:framework_overview}, maintaining an evolving world requires both updating observed states and accounting for changes during unobserved intervals.

In this paper, we introduce \model{}, an online world-state memory framework that integrates these two capabilities for multi-shot long-video generation. It is supported by two complementary modules updating the same shared graph memory. First, an \textbf{observation module} organizes and refreshes visual appearance and states of the scenes, characters and their relationships after each clip generation. Second, an \textbf{off-screen module} captures ongoing processes through auxiliary video rollouts. Their outcomes are merged together, allowing subsequent clips to reflect both prior observed actions and unobserved off-screen evolution.

To evaluate these behaviors, we introduce Revisit-Bench, comprising 64 narratives and 768 shots with repeated visits to three scenes. Its four settings cover state persistence, character--entity relationships, spatial consistency, and off-screen evolution (Fig.~\ref{fig:benchmark}). Dedicated metrics distinguish event realization from subsequent persistence and separately assess dynamic targets and control states that should remain unchanged. Experiments demonstrate improved cross-scene consistency and state maintenance when compared with other agentic baselines. Our contributions are threefold:

\begin{itemize}
    \vspace{-1em}
    \item We introduce an online graph memory that maintains visual references and textual states for characters, entities, and multi-view scenes. After each generated clip, it selectively updates character appearance and location, entity states, scene references, and scene-membership and possession relations while retaining unaffected content.

    \item We propose two complementary modules that update this shared memory: an observation module captures realized changes from generated clips, while an off-screen module advances ongoing processes in unobserved scenes through auxiliary video rollouts. Their combined updates allow subsequent generation to reflect both observed changes and off-screen evolution.

    \item We introduce \bench{} and dedicated metrics to assess four capabilities across repeated scene visits: preserving realized state changes, maintaining character--entity relationships in multi-character narratives, preserving spatial consistency across viewpoints, and advancing off-screen dynamics while retaining states that should remain unchanged.
\end{itemize}

\vspace{-1.5em}
\section{Related Work}
\vspace{-0.5em}

\subsection{Agentic Long Video Generation}
\vspace{-0.5em}
Advances in video foundation models have driven growing interest in long-video generation~\citep{liu2026advancingnarrative,chen2026cinedance,zhou2024storydiffusion,guo2026contextmaster}. Existing approaches~\citep{chen2026CineCrew,kara2025shotadapter,guo2025long,luo2026shotstream,qi2025mask2dit,mao2026multigrid,li2026causal,agarwal2026cosmos3} introduce reference conditioning and causal attention to extend generation beyond the duration limits of a single diffusion pass. Recent agentic frameworks~\citep{long20262A2RD,wang2026storyengine,wang2026any,huang2026vimax,mondal2026canvas,zuo2026filmworld,yin2026framemorrow,zhou2026videomemory,wang2026mavis,yin2026EvoState} improve cross-shot visual consistency by using LLMs~\citep{achiam2023gpt,openai_gpt_image_25_sunburst} for narrative decomposition, reference management, visual context retrieval, and multimodal reflection. However, causal consistency still remains challenging upon revisitation, particularly in preserving realized changes and modeling intervening off-screen evolution. We further demonstrate that more fully harnessing MLLMs' reasoning capabilities for memory updates and off-screen evolution management, in conjunction with disentangled online memory, effectively addresses both challenges.

\vspace{-1em}
\subsection{Memory Mechanism}
\vspace{-0.5em}
Different memory representations have been explored to improve cross-shot consistency. Geometry-based methods~\citep{yu2026worldcrafter,peng2026compressionandretrieval,wu2026addressablememory,duan2026liveworld} maintain reconstructed 3D representations for spatial consistency, but depend on reliable geometric estimates and primarily preserve static scene structure rather than dynamic individual interaction histories. Keyframe-based methods~\citep{hu2026longlive-rag,zhang2025storymem,zhang2025FramePack} select informative historical frames as visual memory, but these frames entangle different subjects' states, causing video models to lose or misattribute subject-specific changes and generate inconsistent scene states. KV-cache methods~\citep{,yang2025longlive,chen2026longlive2,henschel2025streamingt2v,hong2025relic} improve inference efficiency through feature reuse and selective retrieval, but conventional designs retain this implicit organization of content. Predefined storyboard~\citep{long20262A2RD,wang2026storyengine,chen2026CineCrew} references separate visual assets but lack mechanisms for incorporating realized changes, allowing references to become outdated. Therefore, we model long video generation as Markov process for causal consistency based on an online graph memory, which explicitly disentangles subject states and uses the MLLM~\citep{gpt4v,bai2025qwen3vl,qwen38,team2023gemini} to maintain them.
\begin{figure*}[t]
    \centering
    \includegraphics[width=\textwidth]{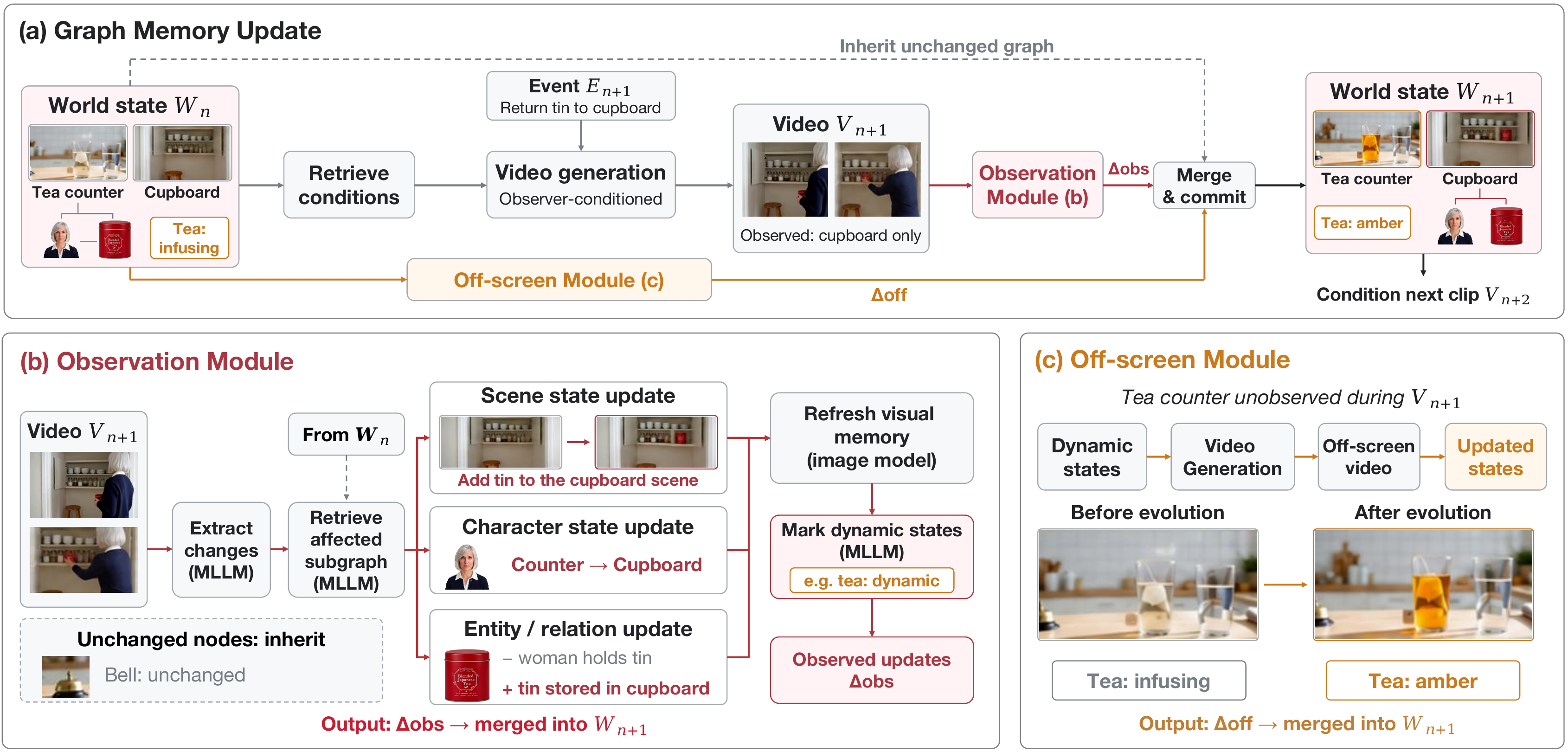}
    \caption{\textbf{Overview of \model{}.}
    (a) Online graph memory integrates observed changes, off-screen evolution, and unchanged states to condition subsequent clips.
    (b) The \textbf{observation module} extracts realized changes from generated clips, updates visual references and relations, and marks ongoing processes.
    (c) The \textbf{off-screen evolution module} advances unobserved processes through auxiliary video rollouts.
    Both modules write their updates to the same world-state memory.}
    \label{fig:pipeline}
    \vspace{-0.5em}
\end{figure*}

\section{Method}
\label{sec:methods}

\subsection{Overview}
\label{sec:overview}

\model{} maintains an online graph memory of world states and updates it through two complementary modules: an \textbf{observation module} that captures changes in generated clips and an \textbf{off-screen module} that advances unobserved dynamics.
As shown in Fig.~\ref{fig:pipeline}, both modules update the same memory to guide the subsequent generation.

Let $V_n$ denote the $n$-th generated clip and $W_n$ the world-state memory after that clip.
The next event $E_{n+1}$ specifies the change in video, which can be action, temporal context, and viewpoint etc. We adopt a Markov assumption, treating $W_n$ as a summary of the history needed for the next transition:
\begin{equation}
\begin{aligned}
&p(W_{n+1}\mid W_{0:n},V_{1:n},E_{1:n+1})\\
&\qquad = p(W_{n+1}\mid W_n,E_{n+1}).
\end{aligned}
\label{eq:markov_transition}
\end{equation}

We first retrieve event-relevant conditions
$C_{n+1}=\mathcal{R}(W_n,E_{n+1})$.
The generation and update process is
\begin{equation}
\begin{aligned}
V_{n+1}
&\sim p_{\mathrm{vid}}(\cdot\mid C_{n+1},E_{n+1}),\\
\Delta^{\mathrm{obs}}_{n+1}
&=\mathcal{U}(W_n,V_{n+1},E_{n+1}),\\
\Delta^{\mathrm{off}}_{n+1}
&=\mathcal{F}(W_n,E_{n+1}),\\
W_{n+1}
&=\mathcal{M}\bigl(
W_n,\Delta^{\mathrm{obs}}_{n+1},
\Delta^{\mathrm{off}}_{n+1}
\bigr).
\end{aligned}
\label{eq:transition_pipeline}
\end{equation}
Here, $\mathcal{U}$ extracts observed changes, $\mathcal{F}$ advances off-screen processes over the corresponding interval, and $\mathcal{M}$ merges their updates while retaining unaffected states.
Auxiliary clips generated by $\mathcal{F}$ update memory but do not appear in the final video.

\subsection{Online Graph Memory}
\label{sec:graph_memory}

The graph memory stores current visual references, textual states, and relationships for scenes, characters, and entities.
It is updated after each generated clip to reflect observed changes and off-screen evolution.

\noindent\textbf{Representation.} We represent the graph memory as $W_n=(\mathcal{N}_n,\mathcal{L}_n)$, where $\mathcal{N}_n$ contains the state nodes and $\mathcal{L}_n$ contains their relations, including scene membership and possession.
Each node $i$ stores
\begin{equation}
s_i^n =
\left(\mathcal{I}_i^n,\mathcal{T}_i^n,d_i^n\right),
\label{eq:node_state}
\end{equation}
where $\mathcal{I}_i^n$ contains image references,
$\mathcal{T}_i^n$ contains textual state annotations, and
$d_i^n$ indicates whether the state involves an ongoing process requiring further evolution.
Characters and entities may be represented within scene nodes or as standalone nodes, as described below.

\noindent\textbf{Retrieval.} Given $E_{n+1}$, an MLLM retrieves the relevant scenes, characters, entities, and relations from $W_n$.
It selects visual references and constructs a text prompt describing the intended action, current states, and viewpoint.
These form $C_{n+1}$ for next video clip generation.

\noindent\textbf{Memory storage.} Across transitions, we store updated subgraphs and reuse unchanged states through pointers without duplicating their assets.
Within each graph, characters and entities are represented as standalone nodes when they leave their scenes.
Upon entering a destination scene, they are incorporated into its scene reference, and their temporary standalone nodes are removed from the current graph.

\subsection{Observation Module State Update}
\label{sec:observation_update}

The observation module $\mathcal{U}$ monitors each generated clip and updates memory from realized changes.
As shown in Fig.~\ref{fig:pipeline}(b), the module performs the following operations:

\noindent\textbf{Evidence selection.}
    Following StoryMem~\cite{zhang2025storymem}, we select keyframes
    $\mathcal{K}_{n+1}$ from $V_{n+1}$ using HPSv3 and CLIP similarity.

\noindent\textbf{Change association.}
    The MLLM compares the generated evidence with stored references and annotations.
    It identifies realized changes and retrieves the affected subgraph
    $H^{\mathrm{upd}}_{n+1}$, including modified subjects, related scenes, and their relations.

\noindent\textbf{Scene update.}
    The MLLM associates overlapping views using shared fixed landmarks and translates observed changes into view-specific editing instructions.
    An image model updates existing scene references using these instructions, previous references, and selected keyframes.
    For a new scene, it constructs viewpoint-specific references from keyframes, removing subjects that have already left.
    The references, a scene caption, and descriptions of realized events initialize the scene node.

\noindent\textbf{Character update.}
    The MLLM updates character locations and checks for appearance changes using
    $\mathcal{K}_{n+1}$, the event description, and existing multi-view references.
    An image model refreshes affected references, and the MLLM updates their textual descriptions.

\noindent\textbf{Entity and relation update.}
    Newly observed entities receive reference images cropped from keyframes.
    The MLLM updates scene membership and possession relations as entities move, are carried, or are stored.
    Entities leaving a scene are detached from it and linked to their carriers.

\noindent\textbf{Dynamic-state marking.}
    The MLLM identifies ongoing processes and links them to supporting frames, relevant viewpoints, and any characters and actions driving them.
    These records retain the original visual evidence, including participating characters, for subsequent off-screen evolution.

The MLLM validates the updated images and textual annotations.
If validation fails, it revises the editing instructions and repeats editing and validation.
The resulting updates form $\Delta^{\mathrm{obs}}_{n+1}$; unaffected states and relations are retained.

\begin{figure}[t]
\centering
\includegraphics[width=\linewidth]{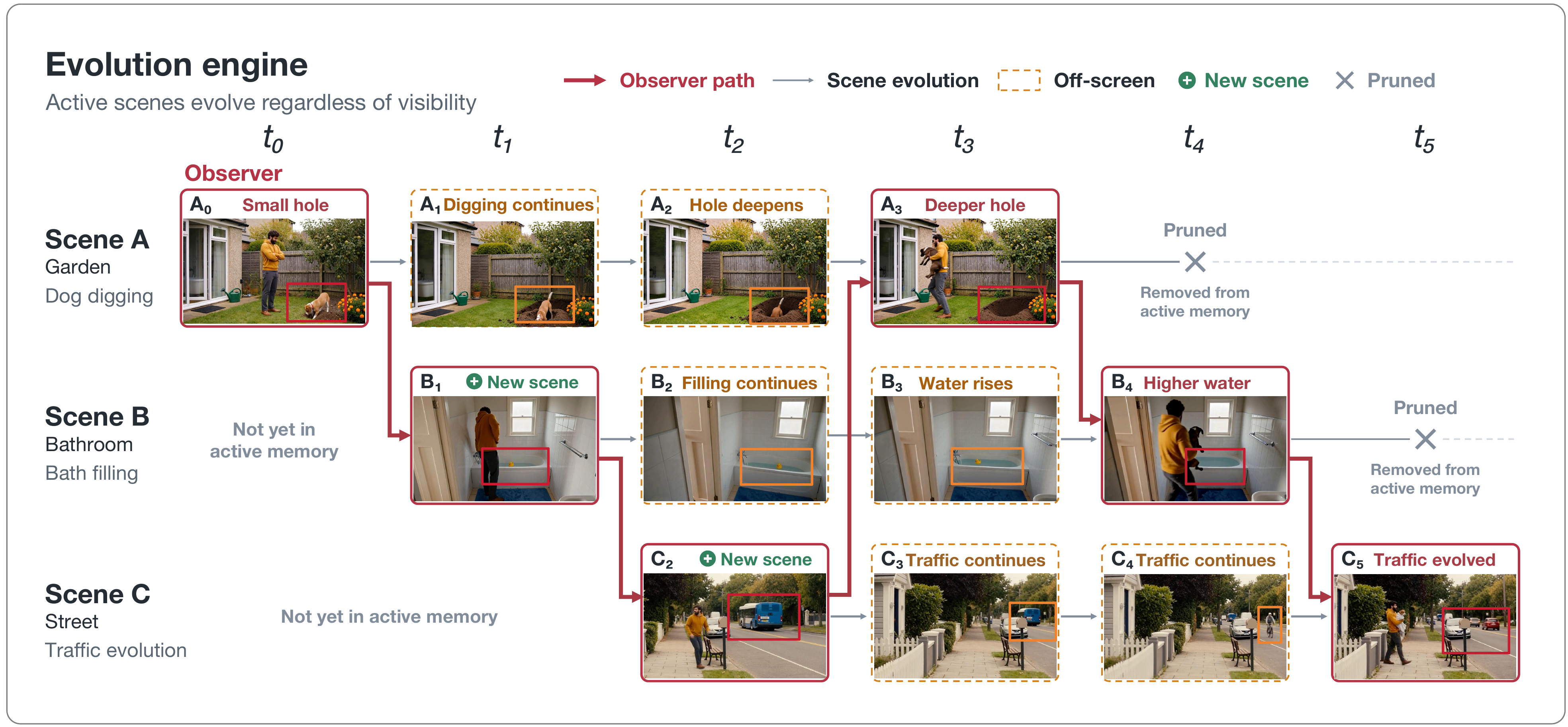} 
\caption{\textbf{Decoupling observation from world evolution.} The evolution engine advances all scenes, including those off-screen, while the observer selects what appears in the final video. Existing methods entangle them within a single video diffusion process.}   
\vspace{-0.5em}
\label{fig:off-screen_overview}
\end{figure}

\subsection{Off-Screen Module State Update}
\label{sec:off-screen module}

As illustrated in Fig.~\ref{fig:off-screen_overview}, we decouple observation from world evolution. The observer renders only the scene in view, while all other active scenes continue to evolve off-screen, so that a revisited scene reflects the time that has passed rather than its last observed state. 

The off-screen module $\mathcal{F}$ evolves ongoing processes outside the current camera view. It uses separate calls to the same video model for auxiliary evolution, allowing the visible clip and unobserved scenes to progress together over the same corresponding time interval. Unlike image editing models, which directly predict an updated image, auxiliary video rollouts explicitly model the evolution process, leveraging temporal priors to generate state changes that may be difficult to specify through endpoint descriptions alone. This is particularly useful for longer-term evolution, where image editing models struggle to accurately depict the resulting states without explicitly modeling the intervening dynamics.

As shown in Fig.~\ref{fig:pipeline}(c), an MLLM planner reads $W_n$ and $E_{n+1}$ to identify relevant off-screen processes and their associated subjects.
It determines which processes should continue and prepares visual references and text instructions specifying their evolution over the unobserved interval.
The video model then generates an auxiliary clip $\widetilde{V}_{n+1}$.

We then apply the observation module $\mathcal{U}$ also to this auxiliary clip, using its evolution instructions as event context.
The extracted changes update the targeted states and relations, forming $\Delta^{\mathrm{off}}_{n+1}$.
Finally, $\mathcal{M}$ combines these updates with observed changes and unchanged states to obtain $W_{n+1}$.
Subsequent clips therefore read memory that reflects both visible outcomes and off-screen evolution.

\begin{figure*}[t]
    \centering
    \includegraphics[width=\textwidth]{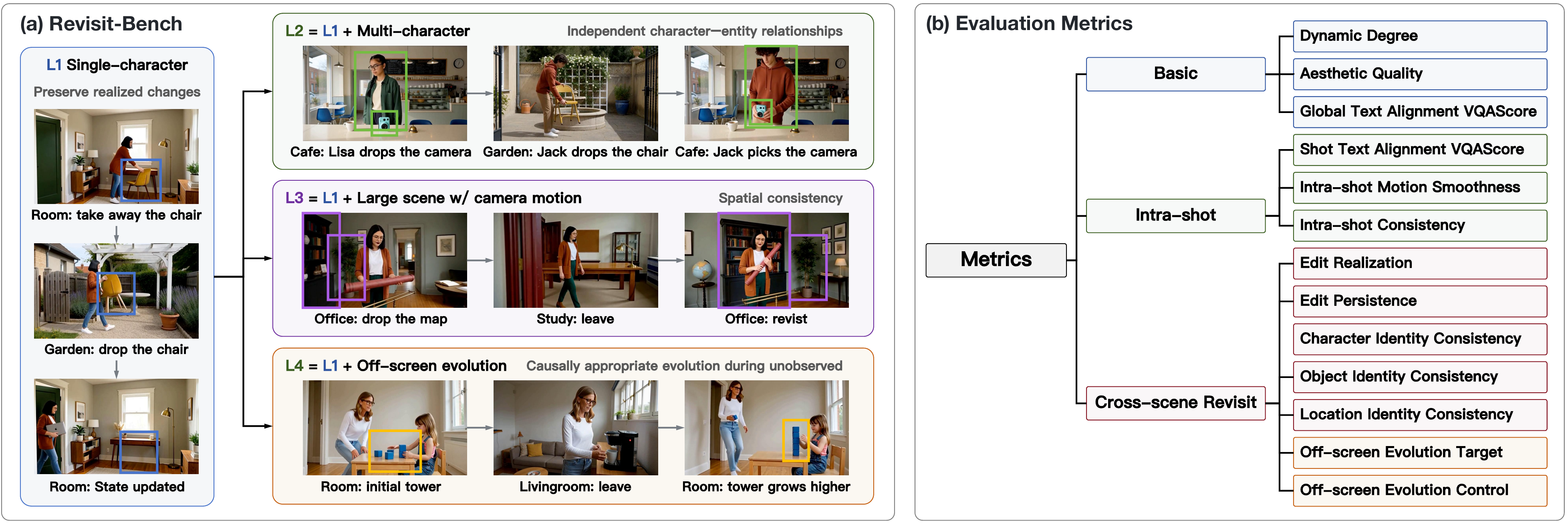}
    \vspace{-1em}
    \caption{\textbf{Overview of \bench{}.}
    (a) Four capability levels assess state persistence, character--entity relationships, spatial consistency, and off-screen evolution through cross-scene revisitation.
    (b) Metrics evaluate basic quality, text--video alignment, intra-shot consistency, edit realization, and cross-scene state persistence, identity preservation, and off-screen evolution.}
    \label{fig:benchmark}
    \vspace{-1em}
\end{figure*}

\section{\bench{}}
\label{sec:benchmark}

Existing long-video generation benchmarks~\citep{lin2024genai-bench,huang2024vbench,he2026entitybench,wei2026videoweaver}, construct diverse multi-shot narratives from shot-level descriptions, emphasizing broad story and style coverage. However, their pooled evaluations provide limited insight into the specific capabilities required for consistent cross-scene revisitation. Meanwhile, commonly used visual feature similarity metrics can saturate across systems sharing the same video generation model, limiting their sensitivity to high-level semantic errors. These metrics also do not explicitly assess whether off-screen states evolve correctly. We therefore introduce \bench{}, a benchmark with four capability levels and dedicated metrics for evaluating state persistence and evolution across scene revisits.

\subsection{Benchmark Construction}
\label{sec:benchmark_construction}

\noindent\textbf{Capability levels.}
As shown in Fig.~\ref{fig:benchmark}(a), \bench{} comprises four levels sharing a common cross-scene revisitation setting. L1 establishes a \textit{single-character} baseline for evaluating the persistence of realized state changes. L2--L4 each extend L1 along a distinct dimension. L2 introduces \textit{multiple characters} to test the maintenance of distinct character--entity relationships. L3 introduces \textit{spatially large scenes with camera motion} to evaluate spatial consistency across viewpoints. L4 introduces ongoing dynamics to assess \textit{off-screen evolution} during unobserved intervals. These extensions retain the common state-persistence requirement while enabling separate assessment of relational, spatial, and dynamic consistency.

\noindent\textbf{Narrative design.}
Each level contains 16 cases, yielding 64 cases and 768 shots in total. Each case comprises 12 shots across three scenes, with each scene appearing four times: an initial visit followed by three revisits. Each shot has a text prompt specifying an event that requires a character to modify the current scene, allowing the resulting changes to be evaluated during subsequent visits.

\subsection{Evaluation Metrics}
\label{sec:evaluation_metrics}

As shown in Fig.~\ref{fig:benchmark}(b), we organize evaluation into basic, intra-shot, and cross-scene revisitation metrics. We adopt established quality and text-alignment measures and introduce semantic-gated consistency metrics and benchmark-specific revisit protocols. Implementation details are provided in Appendix~\ref{app:metric_implementation}.

\subsubsection{Basic Metrics}
\label{sec:basic_metrics}

We adopt VBench~\citep{huang2024vbench} Dynamic Degree (DD) and Aesthetic Quality (Aes.) to assess motion prevalence and visual aesthetics. For global narrative alignment, we apply VQAScore~\citep{lin2024genai-bench} to each story video and its plot summary, denoted VQA-G. We use this measure rather than ViCLIP-based PF-G, whose sparse visual sampling, limited text context, and coarse feature similarity can overlook detailed events and their order.

\subsubsection{Intra-shot Evaluation}
\label{sec:intra_shot_metrics}

VQA-S applies the same VQAScore formulation to individual shots and their full prompts for finer-grained event alignment. To capture semantic inconsistencies missed by feature similarity and low-level continuity measures, we introduce Intra-Cons and Intra-MS. Both multiply an MLLM-based gate assessing character stability, cast correctness, and object stability by a bounded quality factor. Intra-Cons uses the minimum factor over VBench-inspired subject consistency, background consistency, and temporal flickering, whereas Intra-MS uses a factor derived from VBench Motion Smoothness. These factors penalize poor quality without further rewarding scores above their upper thresholds. Since the feature-based factor can also penalize legitimate motion, Intra-Cons should be interpreted alongside Dynamic Degree (DD) and Intra-MS.

\subsubsection{Cross-Scene Revisitation}
\label{sec:revisit_metrics}

\noindent\textbf{Edit Realization (Edit-R) and Persistence (Edit-P).}
We define Edit-R and Edit-P to distinguish edit execution from retention. For Edit-R, the MLLM checks for before-and-after evidence of the edit within the designated shot. For Edit-P, it checks whether the post-edit state is preserved at the opening of subsequent revisit shots. States requiring further evolution are assessed separately by the off-screen evolution metrics.

\noindent\textbf{Identity and spatial consistency.}
ID-Char and ID-Obj use MLLM reference comparisons to assess character appearance and persistent object identity. ID-Char adopts the worst-identity aggregation principle of StoryEngine's MIR~\citep{wang2026storyengine}, preventing one consistent character from masking another's drift. ID-Loc combines MLLM judgments of fixture identity with geometric verification adapted from StoryEngine's GPC~\citep{wang2026storyengine}.

\noindent\textbf{Off-screen evolution score (OES).}
We introduce OES-Tgt and OES-Ctrl for L4. The MLLM compares states before and after an off-screen interval, with each check requiring verified identity correspondence. OES-Tgt assesses whether annotated dynamic targets evolve as expected, while OES-Ctrl assesses whether control states remain unchanged. Reporting both distinguishes appropriate evolution from frozen dynamics or indiscriminate changes.

\begin{table*}[t]
\centering
\setlength{\tabcolsep}{3pt}
\resizebox{\textwidth}{!}{%
\begin{tabular}{llccccccccccccc}
\toprule
 & & \multicolumn{3}{c}{Basic} & \multicolumn{3}{c}{Intra-shot} & \multicolumn{7}{c}{Cross-scene revisit} \\
\cmidrule(lr){3-5}\cmidrule(lr){6-8}\cmidrule(lr){9-15}
Subset & Method & DD$\uparrow$ & Aes.$\uparrow$ & VQA-G$\uparrow$ & VQA-S$\uparrow$ & Intra-Cons$\uparrow$ & Intra-MS$\uparrow$ & Edit-R$\uparrow$ & Edit-P$\uparrow$ & ID-Char$\uparrow$ & ID-Obj$\uparrow$ & ID-Loc$\uparrow$ & OES-Tgt$\uparrow$ & OES-Ctrl$\uparrow$ \\
\midrule
\multirow{3}{*}{Single-char.}
 & MovieAgent & \underline{0.792} & \textbf{0.542} & 0.357 & 0.594 & \underline{0.647} & \underline{0.717} & 0.354 & 0.406 & \underline{0.851} & 0.681 & 0.172 & -- & -- \\
 & StoryEngine & 0.646 & \underline{0.535} & \underline{0.540} & \underline{0.669} & 0.462 & 0.474 & \underline{0.810} & \underline{0.688} & 0.802 & \textbf{0.946} & \underline{0.846} & -- & -- \\
 & Ours & \textbf{0.979} & 0.522 & \textbf{0.629} & \textbf{0.716} & \textbf{0.715} & \textbf{0.878} & \textbf{0.979} & \textbf{0.859} & \textbf{0.868} & \underline{0.869} & \textbf{0.885} & -- & -- \\
\midrule
\multirow{3}{*}{Multi-char.}
 & MovieAgent & 0.792 & \underline{0.517} & 0.734 & 0.766 & \underline{0.510} & \underline{0.652} & 0.388 & 0.083 & \underline{0.740} & 0.750 & 0.148 & -- & -- \\
 & StoryEngine & \underline{0.802} & \textbf{0.530} & \underline{0.782} & \underline{0.827} & 0.369 & 0.379 & \underline{0.782} & \underline{0.531} & 0.701 & \underline{0.859} & \underline{0.805} & -- & -- \\
 & Ours & \textbf{0.813} & 0.513 & \textbf{0.820} & \textbf{0.890} & \textbf{0.562} & \textbf{0.814} & \textbf{0.992} & \textbf{0.875} & \textbf{0.757} & \textbf{0.938} & \textbf{0.936} & -- & -- \\
\midrule
\multirow{3}{*}{Large scene}
 & MovieAgent & \underline{0.573} & \textbf{0.504} & 0.584 & 0.399 & 0.531 & \underline{0.646} & 0.599 & 0.099 & 0.811 & 0.478 & 0.169 & -- & -- \\
 & StoryEngine & 0.542 & 0.484 & \underline{0.746} & \textbf{0.570} & \textbf{0.579} & 0.637 & \underline{0.771} & \underline{0.234} & \underline{0.828} & \underline{0.698} & \underline{0.708} & -- & -- \\
 & Ours & \textbf{0.677} & \textbf{0.504} & \textbf{0.776} & \underline{0.541} & \underline{0.556} & \textbf{0.739} & \textbf{0.917} & \textbf{0.318} & \textbf{0.870} & \textbf{0.781} & \textbf{0.922} & -- & -- \\
\midrule
\multirow{3}{*}{Dynamic scene}
 & MovieAgent & \underline{0.613} & \textbf{0.539} & 0.549 & \underline{0.687} & \underline{0.558} & \underline{0.570} & 0.554 & \underline{0.325} & \textbf{0.831} & 0.314 & 0.341 & 0.292 & 0.328 \\
 & StoryEngine & 0.550 & \underline{0.529} & \underline{0.660} & 0.582 & 0.467 & 0.470 & \underline{0.607} & 0.144 & 0.791 & \underline{0.694} & \underline{0.729} & \underline{0.392} & \underline{0.734} \\
 & Ours & \textbf{0.900} & 0.521 & \textbf{0.756} & \textbf{0.780} & \textbf{0.790} & \textbf{0.878} & \textbf{0.733} & \textbf{0.647} & \underline{0.819} & \textbf{0.814} & \textbf{0.954} & \textbf{0.483} & \textbf{0.901} \\
\midrule
\multirow{3}{*}{All}
 & MovieAgent & \underline{0.692} & \textbf{0.526} & 0.556 & 0.611 & \underline{0.562} & \underline{0.646} & 0.474 & 0.222 & \underline{0.808} & 0.575 & 0.207 & 0.292 & 0.328 \\
 & StoryEngine & 0.635 & \underline{0.519} & \underline{0.682} & \underline{0.662} & 0.469 & 0.490 & \underline{0.742} & \underline{0.416} & 0.780 & \underline{0.806} & \underline{0.772} & \underline{0.392} & \underline{0.734} \\
 & Ours & \textbf{0.842} & 0.515 & \textbf{0.745} & \textbf{0.732} & \textbf{0.655} & \textbf{0.827} & \textbf{0.905} & \textbf{0.675} & \textbf{0.828} & \textbf{0.853} & \textbf{0.924} & \textbf{0.483} & \textbf{0.901} \\
\bottomrule
\end{tabular}}

\caption{\textbf{Quantitative comparison on \bench{} using MiniMax-H3.}
\model{} achieves the best aggregate results on text alignment, intra-shot consistency, and cross-scene revisitation, alongside higher dynamic degree and slightly lower aesthetic quality.
Higher is better; best results per subset are bold, and second-best results are underlined. -- denotes not applicable.}
\label{tab:quantitative_metrics_minimax}
\end{table*}

\section{Experiments}
\label{sec:experiments}

\subsection{Settings}
\label{subsec:experiment-setups}

We compare our method with the agentic long-video generation frameworks StoryEngine~\citep{wang2026storyengine} and MovieAgent~\citep{wu2025movieagent}. These frameworks use keyframe-based memory and predefined global references as visual context. Experiments are conducted on \bench{} using MiniMax-H3~\citep{minimaxh3} and Wan2.2~\citep{wan2025wan} as video generators. We use Qwen-3.8-27B~\citep{qwen38} for all MLLM components (including the evaluation MLLM) and Flux2.0-klein-9B~\citep{flux2} for image generation and editing. 
The evaluator does not access internal memory or agent reasoning traces; it assesses outputs solely based on the generated videos and predefined benchmark annotations. All methods generate videos shot by shot, with each 5\,s shot depicting a single scene. Local models are deployed on NVIDIA A100 GPUs.

\subsection{Quantitative Comparison}

Tab.~\ref{tab:quantitative_metrics_minimax} reports results with MiniMax-H3; results with Wan2.2 are provided in Tab.~\ref{tab:quantitative_metrics_wan} in the appendix. On MiniMax-H3, aggregate gains in Edit-R, Edit-P, and ID-Loc support the effectiveness of our framework in realizing scene changes, retaining their outcomes, and preserving scene identity. Joint improvements in OES-Tgt and OES-Ctrl indicate more selective off-screen evolution, advancing dynamic targets while preserving control states. Higher DD alongside stronger Intra-MS suggests that these consistency gains are not achieved simply by suppressing motion.

\begin{figure*}[h]
    \centering
    \includegraphics[width=\textwidth]{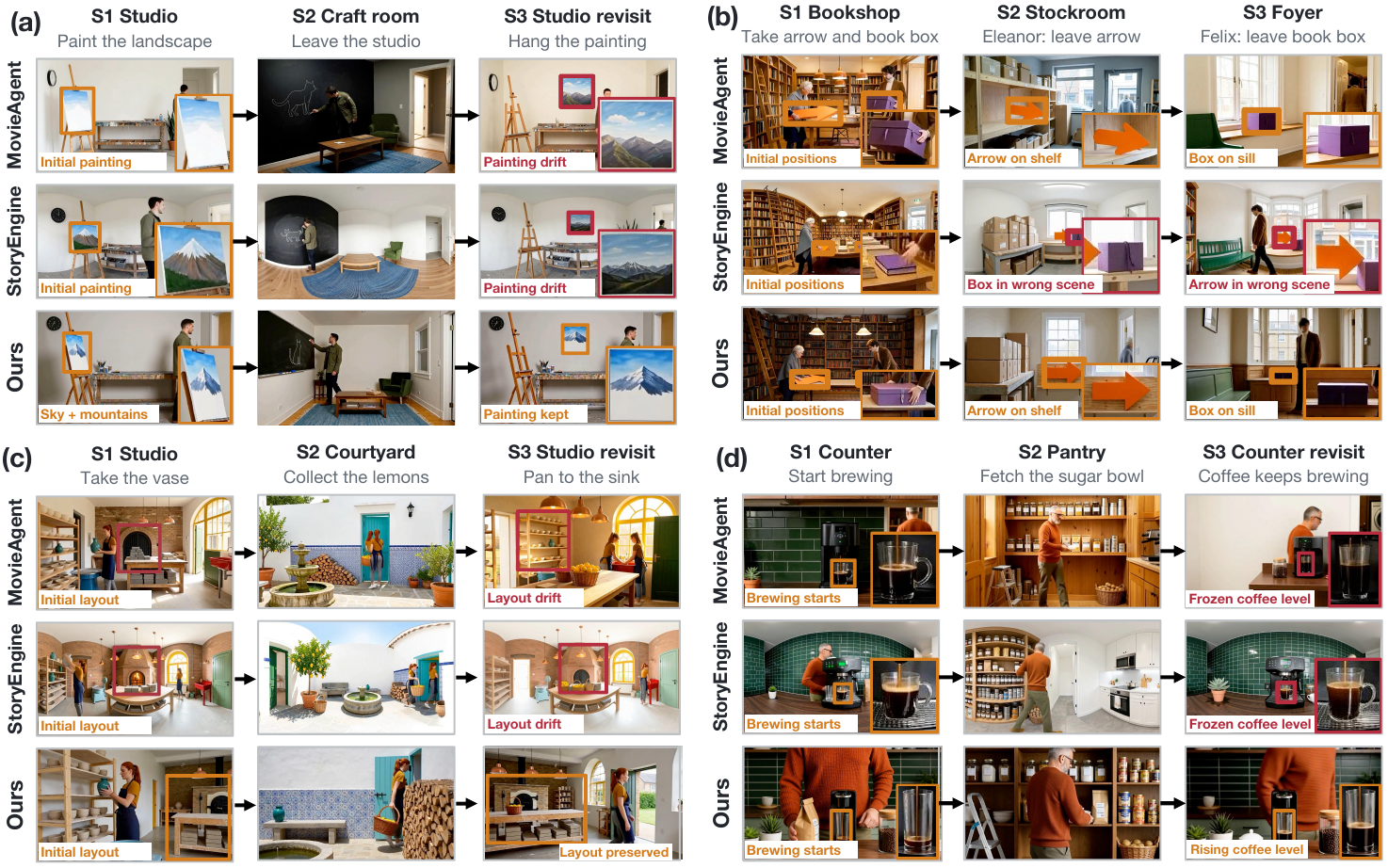}
    \caption{\textbf{Qualitative comparison with Movie Agent and story Engine across four settings of \bench{}.} (a) \model{} preserves painting content across scene revisits (b) It maintains the intended object--scene associations in a multi-character narrative. These examples illustrate that \model{} is able to preserve the changes that occurred and to track the character--entity relationships across complicated scenes. (c) It preserves spatial layout across viewpoint changes. (d) It reflects continued coffee brewing during an off-screen interval. These examples show how \model{} maintains scene states while allowing ongoing processes to evolve during unobserved intervals.}
    \label{fig:qualitative_comparison}
\end{figure*}

\subsection{Qualitative Comparison}

Fig.~\ref{fig:qualitative_comparison} presents qualitative comparisons across the four settings of \bench{}. In panel~(a), \model{} preserves the appearance of the landscape painting when the character returns to hang the painting. The other two baselines both change the painting content. In panel~(b), \model{} places the arrow in the stockroom and the book box in the foyer as instructed, while StoryEngine places them in the wrong scenes. These examples illustrate that \model{} is able to preserve the changes that occurred and to track the character--entity relationships across complicated scenes.

Panel~(c) compares spatial consistency in a large scene with wider viewpoint change. \model{} preserves the arrangement of shelves and fixtures when returning to the studio from a different viewpoint, whereas the baselines exhibit layout drift and scene inconsistency. Panel~(d) illustrates off-screen evolution: the coffee level increases during the visit to the pantry, while both baselines retain a largely unchanged level. These examples show how \model{} maintains scene states while allowing ongoing processes to evolve during unobserved intervals.

\subsection{Ablation}
\label{sec:ablation}

\noindent\textbf{Proposed modules.}
Tab.~\ref{tab:ablation_module} evaluates the effect of progressively adding each module to the baseline, using a sliding-window memory that retains up to 10 keyframes. We use the dynamic-scene subset (L4) of \bench{} as the test set. Online graph memory improves edit persistence and character, object, and location identity, supporting explicit maintenance of subject states and relations. Multi-view updating further improves edit realization, persistence, and object identity, indicating more effective propagation of scene changes across views. Finally, dynamic-aware off-screen evolution improves both OES-Tgt and OES-Ctrl, supporting selective advancement of dynamic states while preserving control states. Taken together, these results indicate that the full framework offers the best overall balance across cross-scene revisit metrics.

\begin{table}[h]
\centering
\setlength{\tabcolsep}{3pt}
\resizebox{0.7\textwidth}{!}{%
\begin{tabular}{lccccccc}
\toprule
Module ablation & Edit-R & Edit-P & ID-Char & ID-Obj & ID-Loc & OES-Tgt & OES-Ctrl \\
\midrule
Sliding window & 0.680 & 0.458 & 0.705 & 0.000 & 0.126 & 0.100 & 0.100 \\
+ Graph memory & 0.612 & 0.550 & \textbf{0.866} & 0.775 & 0.905 & 0.300 & 0.867 \\
+ Multi-view update & 0.683 & 0.633 & 0.814 & \textbf{0.900} & 0.862 & 0.350 & 0.650 \\
+ Off-screen evolution (Ours) & \textbf{0.733} & \textbf{0.647} & 0.819 & 0.814 & \textbf{0.954} & \textbf{0.483} & \textbf{0.901} \\
\bottomrule
\end{tabular}}
\caption{Cumulative module ablation on cross-scene revisit metrics. Each row adds one component to the preceding configuration.}
\label{tab:ablation_module}
\end{table}

\begin{figure}[h]
\centering
\includegraphics[width=0.6\linewidth]{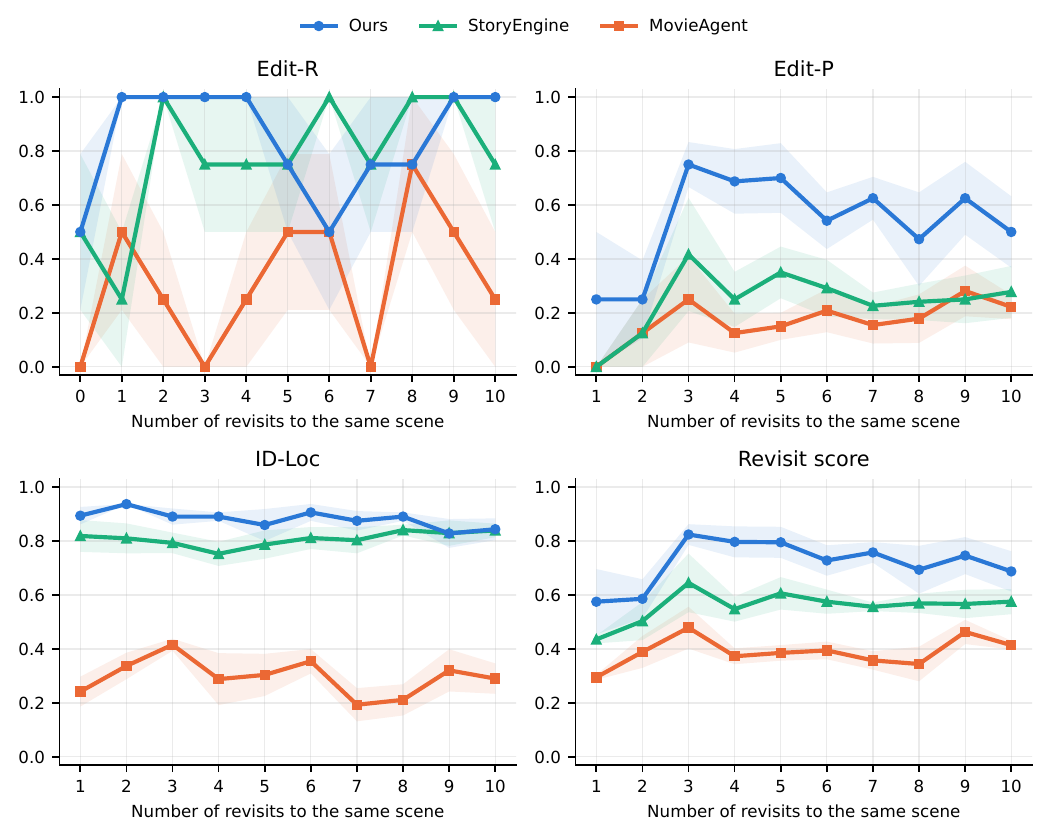} 
\vspace{-0.5em}
\caption{\textbf{Error accumulation over repeated revisits.}}   
\label{fig:drifting_bench}
\vspace{-0.5em}
\end{figure}

\noindent\textbf{State maintenance over repeated revisits.}
We evaluate whether repeated memory updates lead to performance degradation or state drift. We construct 10 cases of 22 shots each, in which a character alternates between two scenes and modifies the current scene in every shot. Each scene is visited 11 times: an initial visit followed by 10 revisits. As shown in Fig.~\ref{fig:drifting_bench}, \model{} consistently outperforms both baselines on Edit-P, ID-Loc, and the overall revisit score throughout repeated revisitation. Higher Edit-P indicates more reliable retention of previous scene changes, while relatively stable ID-Loc demonstrates sustained scene identity across successive updates. Strong Edit-R at later revisits further shows that \model{} continues to execute new changes while retaining earlier ones. The persistent advantage in revisit scores supports the effectiveness of online graph memory in maintaining an evolving world over extended generation horizons.

\noindent\textbf{Sensitivity to different foundation models.}
We evaluate the agentic framework's sensitivity to its foundation models by independently replacing Qwen3.8-27B~\citep{qwen38}, MiniMax-H3~\citep{minimaxh3}, and Flux2-klein~\citep{flux2} with GPT-6~\citep{achiam2023gpt}, Kling4.0-Flash~\citep{kling4.0}, and Flux3-klein~\citep{bfl2026flux3image} as the LLM, video, and image backbones, respectively. We also evaluate their joint replacement while keeping the remaining configuration fixed. Four cases are sampled from each level of \bench{}, yielding a balanced 16-case evaluation set.

Tab.~\ref{tab:sensitivity_foundation} shows complementary benefits from different backbone substitutions. The LLM replacement primarily improves edit realization. Both visual backbone replacements improve location consistency and off-screen target evolution, with the image backbone favoring object identity and the video backbone favoring aesthetic quality and character consistency. Combining all three replacements achieves the strongest edit realization, edit persistence, location consistency, and off-screen evolution scores, demonstrating that the framework can benefit from advances in its foundation models.

\begin{table}[h]
\centering
\setlength{\tabcolsep}{4pt}
\resizebox{0.7\linewidth}{!}{%
\begin{tabular}{l|cccccccc}
\toprule
Variant & Aes. & Edit-R & Edit-P & ID-Char & ID-Obj & ID-Loc & OES-Tgt & OES-Ctrl \\
\midrule
Ours (default) & 0.562 & 0.930 & 0.589 & 0.838 & 0.833 & 0.752 & 0.408 & 0.825 \\
LLM $\rightarrow$ GPT6 & 0.554 & 0.954 & 0.581 & 0.819 & 0.833 & 0.788 & 0.421 & 0.805 \\
Image $\rightarrow$ FLUX3.0 Klein & 0.563 & 0.895 & 0.638 & 0.854 & \textbf{0.869} & 0.913 & 0.500 & 0.836 \\
Video $\rightarrow$ Kling4.0 & \textbf{0.628} & 0.922 & 0.608 & \textbf{0.938} & 0.812 & 0.908 & 0.525 & 0.830 \\
LLM + Image + Video & 0.608 & \textbf{0.975} & \textbf{0.667} & 0.912 & 0.856 & \textbf{0.926} & \textbf{0.538} & \textbf{0.859} \\
\bottomrule
\end{tabular}}
\vspace{-0.5em}
\caption{\textbf{Sensitivity to the component foundation models.}}
\label{tab:sensitivity_foundation}
\vspace{-0.5em}
\end{table}

\noindent\textbf{Time cost.} We measure per-shot runtime on eight NVIDIA A100 80GB GPUs with locally deployed MiniMax-H3~\citep{minimaxh3}, Qwen3.8-27B~\citep{qwen38}, and Flux2.0-klein~\citep{flux2}. As shown in Tab.~\ref{tab:runtime}, \model{} takes 679\,s per shot, approximately 16\% longer than StoryEngine~\citep{wang2026storyengine}. Online memory updates account for 126\,s, while lower planning time partially offsets the additional memory-maintenance and video-generation costs. This additional computation supports state maintenance and off-screen evolution, delivering stronger cross-scene revisitation consistency as demonstrated by our quantitative and qualitative comparisons.

\begin{table}[h]
\centering
\setlength{\tabcolsep}{4pt}
\resizebox{0.6\linewidth}{!}{
\begin{tabular}{l|ccc|c}
\toprule
Method & Planning(s) & Memory update(s) & Video generation(s) & Total(s) \\
\midrule
MovieAgent  & \phantom{0}68 & --  & 299 & 367 \\
StoryEngine & 310 & --  & 274 & 584 \\
Ours        & 208 & 126 & 345 & 679 \\
\bottomrule
\end{tabular}
}
\caption{\textbf{Comparison on generation time per shot.}}
\label{tab:runtime}
\vspace{-1em}
\end{table}

\noindent\textbf{More ablation experiments.} Please refer App.~\ref{app:ablation} for more ablation study, including comparison on Wan Model~\citep{wan2025wan}, comparison on ST-Bench~\citep{zhang2025storymem}, ablation of additional module designs, error correction with the robustness module, robustness to the judge LLM, etc..

\vspace{-1em}
\subsection{Generalization to Multiple Scenarios}
\begin{figure}[h]
\centering
\vspace{-0.5em}
\includegraphics[width=\linewidth]{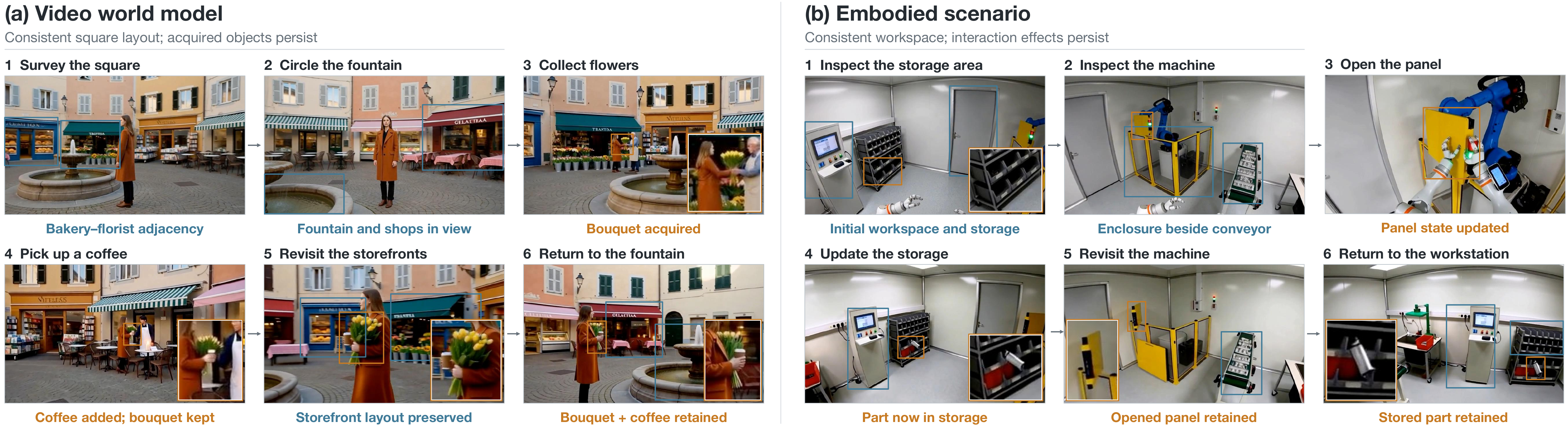} 
\vspace{-1.5em}
\caption{\textbf{Spatial consistency and state persistence across world model applications.}}   
\label{fig:generalization_world_model}
\vspace{-0.5em}
\end{figure}

We further explore \model{} as global memory for continuous world generation. Since our current causal-generation setup lacks intermediate reference injection, we use clip-by-clip bidirectional generation as a proof of concept. In Fig.~\ref{fig:generalization_world_model}(a), the storefront layout remains consistent while acquired flowers and coffee persist during exploration. In Fig.~\ref{fig:generalization_world_model}(b), the opened panel and stored part retain their updated states across viewpoint changes. These examples demonstrate the potential for jointly modeling evolving environments, character--environment interactions, and spatial consistency beyond multi-shot storytelling.

\vspace{-1em}
\section{Conclusion}
\label{sec:conclusion}
\vspace{-0.5em}
We presented \model{}, an online graph-memory framework for multi-shot long-video generation. Its observation and off-screen modules jointly maintain evolving world states by incorporating realized changes from generated clips and advancing ongoing processes during unobserved intervals. We also introduced Revisit-Bench and dedicated metrics for evaluating state persistence, relational and spatial consistency, and off-screen evolution. Experiments demonstrate improved state maintenance and cross-scene consistency over existing agentic baselines.

\noindent \textbf{Future work.} More flexible tool orchestration in the agentic framework could enable adaptive coordination of retrieval, image editing, video rollouts, and verification according to evolving states and task requirements. The multimodal representations of graph nodes could also incorporate untextured 3D proxy models and other geometric representations to strengthen spatial consistency.

\clearpage
\section{LLM Usage}
We use Qwen3.8-27B as a multimodal language model for memory retrieval, state updates, off-screen evolution planning, and verification in our framework (Section~\ref{sec:methods}), as well as for automated evaluation in Revisit-Bench (Section~\ref{sec:benchmark} and Appendix~\ref{app:metric_implementation}). Claude Code was used to assist with code implementation and debugging. GPT-6 was used for grammar checking and language polishing during manuscript preparation. All research design, experimental decisions, and reported results were reviewed and verified by the authors.

\bibliographystyle{abbrvnat}
\bibliography{main}

\newpage
\appendix


\section{Implementation Details}
\label{app:implement}

\subsection{Overall Architecture}
\label{app:agent_architecture}

\model{} processes a storyboard containing shot descriptions, first-frame descriptions, cut indicators, and location identities. Shots are generated sequentially while a persistent world-state memory stores visual references, subject states, relations, and visit histories. Before revisitation, the agent audits existing memory and advances relevant off-screen dynamics. It then retrieves references, generates the visible shot, verifies the outcome, and updates memory.

The framework coordinates an MLLM for planning, state reasoning, and verification, an image model for reference generation and editing, and a video model for shot synthesis. Videos are generated at $832\times480$ resolution with 124 frames at 24 fps. Reasoning skills alternate task and reflection calls for at most three rounds.

\subsection{Main Agent Modules}
\label{app:agent_modules}

\noindent \textbf{Story-level compilation.}
Before generation, the MLLM constructs a registry of locations, characters, objects, initial inventories, and shot-level casts. It rewrites shot descriptions to resolve references and specify initial states, actions, and ending states. Rewrites failing validation retain their original descriptions. This stage runs once per story.

\noindent \textbf{Memory preparation and off-screen evolution.}
When entering a previously visited location, the guard first audits its memory. If ongoing processes are recorded, the MLLM estimates elapsed story time and plans their evolution. A separate video-model call renders an auxiliary rollout from stored dynamic frames and relevant character references. Its ending frame refreshes scene memory and can initialize the returning shot. Auxiliary videos are excluded from the final narrative.

\noindent \textbf{Reference retrieval and visible generation.}
For each shot, the agent retrieves relevant scene, character, and object references from the prepared memory. Characters receive face, front, and side references before their first appearance and subsequently reuse their current versions. Holder associations identify carried objects. The MLLM writes the video prompt from shot text and textual descriptions of retrieved references. A compatible evolved frame supplies the hard first frame. Continuing shots otherwise use the preceding ending frame. Potentially stale scene references are omitted when an evolved first frame is used. The video model generates the shot, which the guard checks before memory updating.

\noindent \textbf{Multi-view scene update.}
After generation, the agent first updates the location's scene views. Each location stores up to five person-free directional views with overlapping landmarks. From nine sampled frames, the MLLM identifies observed directions and translates realized changes into view-specific object operations. The image editor proposes two candidates per round, with MLLM verification for at most three rounds. Composite updating restricts replacement to feathered masks intersecting localized object boxes with changed-image regions, preserving unrelated background pixels. Edited views pass guard validation before commitment.

\noindent \textbf{Dynamic and identity updates.}
The agent next saves person-containing dynamic frames separately from scene views and reannotates ongoing processes with supporting frames, associated characters, visible directions, and last-observed shots. Dynamic states in unobserved views are inherited. It then compares character references with the shot's ending frame and updates appearance references when changes are observed. Finally, the resulting state and visit-ending evidence are recorded in the timeline for subsequent retrieval and evolution.

\begin{figure*}[t]
    \centering
    \includegraphics[width=\textwidth]{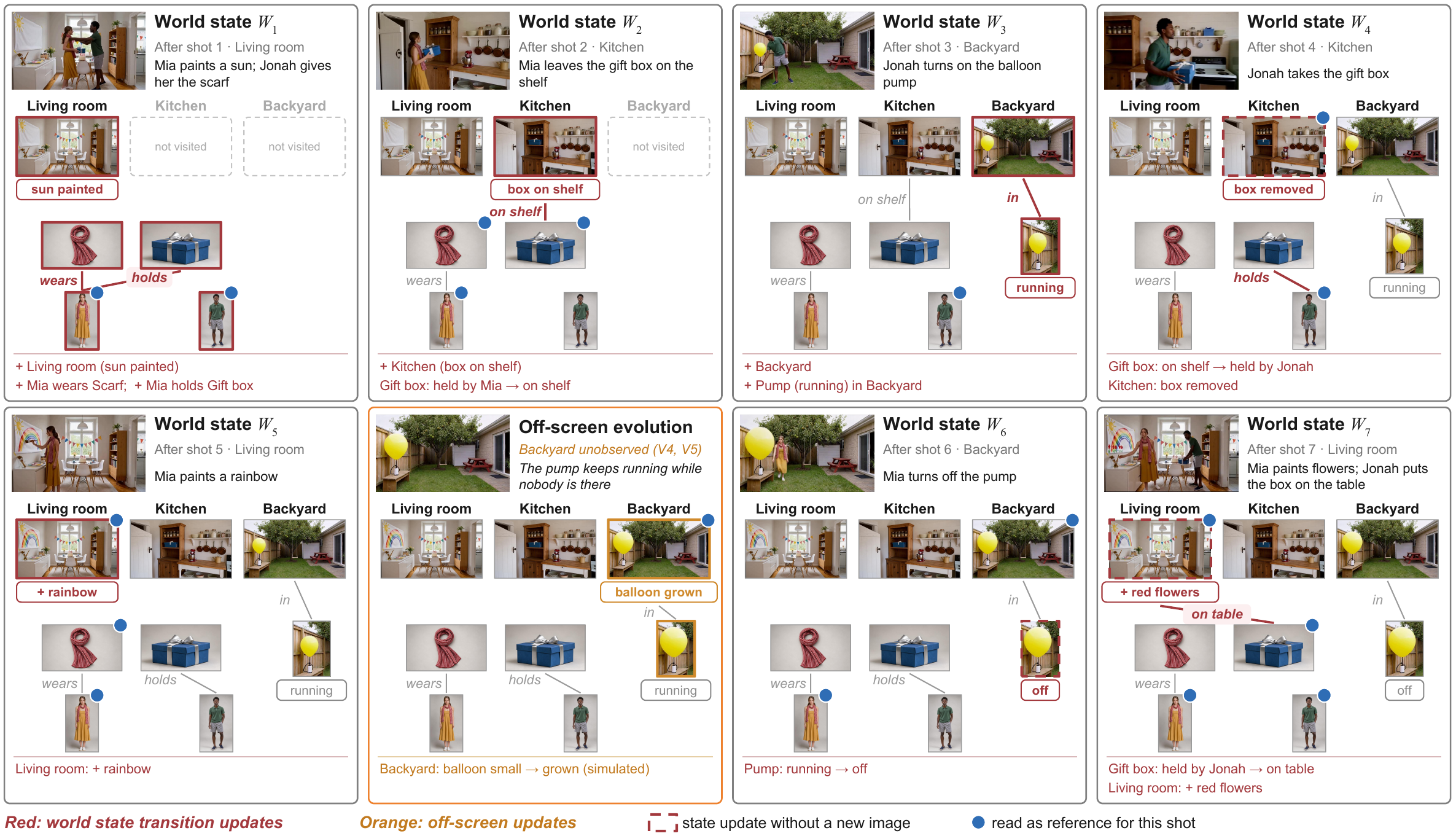}
    \vspace{-1em}
    \caption{\textbf{Full graph update history for a seven-shot story.} Each panel shows keyframe $V_n$ and the resulting world state $W_n$.}
    \label{fig:graph_mem_history}
    \vspace{-1em}
\end{figure*}

\subsection{Robustness Modules}
\label{app:agent_robustness}

Memory can be corrupted by three types of errors. Image editing may remove or alter unrelated scene content. Textual state updates may record incorrect object states or process stages. Video generation may omit intended actions, lose objects, or reverse ongoing processes. Once reused as conditioning, these errors can propagate across revisits. The guard addresses these sources through complementary checks before and after memory commitment.

\noindent \textbf{Visual write validation and local repair.}
To intercept image-editing errors and corrupted video frames before storage, the MLLM compares proposed scene views and dynamic frames with previous evidence. Changes explained by current actions, ongoing processes, and recent visits are permitted. Unexplained disappearance, movement, or alteration triggers repair. Newly appearing content alone is not rejected because previous memory may be incomplete. Flagged regions are restored without overwriting intended edits, then rechecked. Failed scene edits may first be regenerated; unresolved updates retain the previous state.

\noindent \textbf{Memory auditing and state synchronization.}
To correct visual and textual errors already stored in memory, the agent checks a revisited location's images and text against historical views, observed frames, and change logs. Findings require an independent confirmation before image repair or textual revision. Process stages are inferred from recent visual evidence independently of stored text, preventing stale descriptions from anchoring the judgment. Continuing-process annotations are advanced when newer evidence establishes a later stage.

\noindent \textbf{Video verification and fallback.}
To detect video-generation errors before reuse, the guard checks generated endings against matching scene views and compares ongoing processes between starting and ending frames for unjustified regression. Action-induced stopping or reversal is permitted. If a shot fails, an image model constructs an expected ending state for memory and subsequent conditioning, while the original video remains in the final narrative. The fallback directly updates its corresponding scene view. Off-screen outcomes are also verified. Invalid rollouts can use image-editing fallback, while regressive plans are discarded in favor of previous visit-ending evidence. Visible shots are generated once by default. Multi-trial rollout verification and missing-object restoration are optional and were not enabled for the main benchmark.

\subsection{An Example of Full Graph Memory History}

Fig.~\ref{fig:graph_mem_history} traces the world states $W_1$ through $W_7$ of a seven-shot story across three locations. The graph tracks scene edits and object relations separately. The living-room painting accumulates a sun, a rainbow, and red flowers across visits. Meanwhile, the same gift box moves from Mia's hands to the kitchen shelf, then to Jonah's hands, and finally to the living-room table. Unchanged relations, such as Mia wearing the scarf, are inherited across transitions.

The history also shows how observed and off-screen updates interact. Jonah starts the balloon pump in shot~3. The backyard is unobserved in shots~4 and~5, so an auxiliary rollout advances the balloon's inflation before the camera returns. The evolved state conditions shot~6, in which Mia turns the pump off. Red marks updates from visible shots, orange marks off-screen updates, and blue dots identify references retrieved for generation. Dashed red outlines indicate state updates that retain the existing image.

\section{Metric Implementation Details}
\label{app:metric_implementation}

\subsection{Common Evaluation Protocol}
\label{app:metric_protocol}

Scores range from 0 to 1, with higher values indicating better performance. We average shot-level scores within each case and macro-average over applicable cases. Aes. is frame-weighted, and ID-Char uses worst-character aggregation. Non-applicable values are excluded, with contributing case counts recorded per metric. Missing expected subjects and valid \texttt{unclear} judgments receive zero; failed judge calls are excluded and counted separately. Qwen3.8-27B provides all semantic judgments and VQAScore evaluations. Annotations and plot summaries are manually authored and specify expected identities, appearance changes, casts, edits, and revisit states. OES metrics apply to L4 only.

\subsection{Basic Quality and Text Alignment}
\label{app:basic_alignment}

We directly adopt VBench Dynamic Degree (DD) and Aesthetic Quality (Aes.)~\citep{huang2024vbench}. VQAScore~\citep{lin2024genai-bench} measures alignment through affirmative-answer probability with thinking disabled. VQA-G compares chronologically concatenated story videos, encoded at 480p and 16 fps, with plot summaries describing characters, locations, actions, and event order. VQA-S compares each shot with its full prompt. Revisit prompts describe incremental actions without supplying the expected persistent state. These protocols replace ViCLIP-based PF-G and PF-S to reduce limitations from sparse frame sampling and restricted text context.

\subsection{Semantic-Gated Intra-shot Metrics}
\label{app:intra_metrics}

Feature similarity can overlook identity drift, extra characters, and unstable objects, while raw motion-smoothness scores are nearly saturated among the evaluated methods. Thus we introduce Intra-Cons and Intra-MS, combining semantic judgments with bounded quality floors to expose semantic errors while penalizing visibly poor continuity.

\noindent \textbf{Semantic gate.}
Given six uniformly sampled frames, the shot prompt, and expected character descriptions, the MLLM rates character stability, cast correctness, and object stability from 1 to 5. These assess appearance drift, unexpected or duplicated people, and unexplained object changes. Ratings are mapped to
\begin{equation}
g(r)=
\begin{cases}
0, & r\leq 2,\\
\sqrt{(r-1)/4}, & r>2.
\end{cases}
\label{eq:semantic_rating_gate}
\end{equation}
To independently check excess people, Mask R-CNN evaluates eight frames. Detections require confidence at least 0.8 and relative area at least 0.003, with nested detections merged. Let $\rho_{\mathrm{extra}}$ be the fraction exceeding the expected cast size. We compute
\begin{equation}
\begin{aligned}
\hat{g}_{\mathrm{cast}}
&=\min\{g(r_{\mathrm{cast}}),1-\rho_{\mathrm{extra}}\},\\
G_{\mathrm{sem}}
&=g(r_{\mathrm{char}})\hat{g}_{\mathrm{cast}}g(r_{\mathrm{obj}}).
\end{aligned}
\label{eq:intra_semantic_gate}
\end{equation}
For casts annotated with \texttt{passers-by}, arbitrary background pedestrians are permitted and the detector's count constraint is disabled. The cast gate then equals $g(r_{\mathrm{cast}})$.

\noindent \textbf{Bounded quality floors.}
The semantic gate is combined with visual continuity features to penalize low-level artifacts. We adapt VBench's subject, background, and flicker features, using DINOv2 for subject features and computing flickering on all shots. These three features use every other frame. Motion smoothness uses VBench's AMT-S implementation. Each feature $s_k$ is mapped to
\begin{equation}
q_k=\operatorname{clip}_{[0,1]}\!\left(
\frac{s_k-\ell_k}{u_k-\ell_k}
\right).
\label{eq:quality_floor}
\end{equation}
This penalizes insufficient quality without further rewarding scores above $u_k$. Tab.~\ref{tab:quality_floor_thresholds} gives thresholds fixed across methods, using the first and tenth percentiles of preliminary pools containing 189 shots for subject, background, and flicker, and 1104 shots for MS.

\begin{wraptable}{r}{0.6\linewidth}
\centering
\vspace{-1em}
\resizebox{\linewidth}{!}{
\begin{tabular}{lcccc}
\hline
 & Subject consistency & Background consistency & Temporal flickering & Motion smoothness \\
\hline
$\ell_k$ & 0.79 & 0.87 & 0.958 & 0.9879 \\
$u_k$     & 0.85 & 0.91 & 0.975 & 0.9935 \\
\hline
\end{tabular}}
\caption{Fixed lower and upper thresholds for quality floors.}
\label{tab:quality_floor_thresholds}
\vspace{-1em}
\end{wraptable}

\noindent \textbf{Camera-aware evaluation.}
Legitimate camera motion can lower feature consistency, whereas a static output can avoid such penalties despite a required pan. For camera-annotated shots, we compensate for rotation and separately assess motion coverage. Background homographies are estimated using person-masked SIFT and USAC-MAGSAC with at least 15 inliers. Background and flicker comparisons use aligned, mutually visible regions. The background reference switches to the previous frame when overlap falls below 50\%. Subject features remain unwarped, using the most recent reference retaining at least 90\% of the current field of view. For MS, neighboring frames are aligned to the middle frame before interpolation.

We estimate accumulated yaw $\hat{\theta}$ from the homography chain and compare it with the annotated full-credit angle $\theta_{\mathrm{req}}$
\begin{equation}
\begin{aligned}
c_{\mathrm{cam}}
&=\operatorname{clip}_{[0,1]}
\left(\frac{\hat{\theta}}{\theta_{\mathrm{req}}}\right),\\
G_{\mathrm{cam}}
&=\frac{1+c_{\mathrm{cam}}}{2}.
\end{aligned}
\label{eq:camera_coverage_gate}
\end{equation}
A shot with no realized pan receives at most half credit. Unannotated shots retain their original features and use $G_{\mathrm{cam}}=1$.

\noindent \textbf{Final scores.}
Using compensated features where applicable, we compute
\begin{equation}
\begin{aligned}
S_{\mathrm{Cons}}
&=G_{\mathrm{sem}}G_{\mathrm{cam}}
\min\{q_{\mathrm{sub}},q_{\mathrm{bg}},q_{\mathrm{flk}}\},\\
S_{\mathrm{MS}}
&=G_{\mathrm{sem}}G_{\mathrm{cam}}q_{\mathrm{MS}}.
\end{aligned}
\label{eq:intra_consistency}
\end{equation}
The minimum floor prevents strong features from masking a weak continuity component. Scores are averaged over shots with valid semantic judgments. Since compensation does not remove all effects of legitimate motion, Intra-Cons should be interpreted alongside DD and Intra-MS.

\vspace{-1em}
\subsection{Cross-Scene Revisitation Metrics}
\label{app:revisit_metrics}

Appearance similarity alone cannot establish that an edit occurred, persisted, or evolved appropriately. We therefore evaluate event execution, state retention, identity correspondence, and off-screen evolution separately.

\noindent \textbf{Reference evidence.}
Revisit checks use the earliest clear view within approximately the returning shot's first second. Previous-visit evidence normally uses frames at 85\% and 98\% of its final shot. If camera motion removes the relevant content, previous frame specifies earlier positions. For each queried object, the judge uses its last clearly visible reference state.

\noindent \textbf{Edit realization.}
Edit-R requires evidence that an annotated edit actually occurs, rather than merely showing its desired outcome. For edits $\mathcal{E}$, the MLLM assigns $b_e=1$ only when a sampled frame shows the before-state and a later frame shows the after-state
\begin{equation}
S_{\mathrm{Edit\text{-}R}}=
\frac{1}{|\mathcal{E}|}\sum_{e\in\mathcal{E}}b_e.
\label{eq:edit_realization}
\end{equation}

\vspace{-0.5em}
\noindent \textbf{Edit persistence.}
Edit-P separately tests whether post-edit states survive intervening scene visits. For each edit--revisit pair, the MLLM checks the state at the revisit opening. Eligible pairs $\mathcal{P}$ require same-location verification with at least eight non-degenerate GPC inliers. States annotated for continued evolution or turnover are evaluated by OES instead. With $p_{er}$ indicating successful retention,
\begin{equation}
S_{\mathrm{Edit\text{-}P}}=
\frac{1}{|\mathcal{P}|}\sum_{(e,r)\in\mathcal{P}}p_{er}.
\label{eq:edit_persistence}
\end{equation}

\vspace{-0.5em}
\noindent \textbf{Character identity.}
ID-Char evaluates full appearance and prevents one stable character from masking another's drift. For each annotated character $c$, the MLLM jointly compares the clearest screenshot from each expected shot, using the screenshot with the largest visible character area as reference. It rates face, hair, clothing, and body consistency from 1 to 5, ignoring pose, distance, and occlusion. Ratings become $a_{cj}=(r_{cj}-1)/4$, with missing appearances assigned zero. Adopting MIR's worst-identity aggregation~\citep{wang2026storyengine}, we compute
\begin{equation}
S_{\mathrm{char}}=
\min_{c\in\mathcal{C}}
\frac{1}{|\mathcal{J}_c|}
\sum_{j\in\mathcal{J}_c}a_{cj},
\label{eq:character_identity}
\end{equation}
where $\mathcal{J}_c$ indexes expected shots. Cases without annotated characters have no ID-Char value.

\noindent \textbf{Object identity.}
ID-Obj separately assesses persistent interaction and edit targets. For each object--revisit pair, the MLLM returns a binary identity judgment against its reference image. Absence from either image receives zero. The case score averages eligible checks.

\noindent \textbf{Location identity.}
ID-Loc combines semantic identity of persistent fixtures with spatial correspondence. We adapt GPC~\citep{wang2026storyengine} to compare each revisit with its best-matching prior view, retaining spatially distributed planar matches to accommodate camera rotation. To avoid early geometric saturation, we raise the inlier threshold from 15 to 200. With $n$ admissible inliers and MLLM-assessed fixture identity $s_{\mathrm{fixture}}$,
\begin{equation}
S_{\mathrm{loc}}=
\frac{1}{2}\left(
s_{\mathrm{fixture}}+\frac{\min(n,200)}{200}
\right).
\label{eq:location_identity}
\end{equation}
Selecting compatible views reduces penalties for viewpoint changes, while the two components assess both fixture identity and spatial structure.

\noindent \textbf{Off-screen evolution.}
Change alone can reward scene redrawing or indiscriminate evolution. We introduce identity-gated target and control checks to distinguish appropriate dynamics from these failures. The MLLM compares the previous visit's last visible states with the revisit opening. Targets pass only when the same entity reaches its annotated state with the correct direction and extent of change. Frozen, insufficient, excessive, or reversed evolution fails; turnover targets require the annotated renewal. Controls must retain their prescribed states, including static objects, completed processes, and tasks without an active agent.

Let $i_j$ indicate identity correspondence, $t_j$ target correctness, and $c_j$ control correctness. For applicable target and control sets,
\begin{equation}
\begin{aligned}
S_{\mathrm{OES\text{-}Tgt}}
&=\frac{1}{|\mathcal{T}|}\sum_{j\in\mathcal{T}}i_jt_j,\\
S_{\mathrm{OES\text{-}Ctrl}}
&=\frac{1}{|\mathcal{C}_{\mathrm{ctrl}}|}
\sum_{j\in\mathcal{C}_{\mathrm{ctrl}}}i_jc_j.
\end{aligned}
\label{eq:offscreen_scores}
\end{equation}
Identity failures receive zero. Reporting both scores distinguishes selective evolution from globally frozen or indiscriminately changed states.

\vspace{-1em}
\subsection{Aggregate Scores}
\label{app:metric_aggregates}

For summary analyses, we first aggregate available components within each case
\begin{equation}
\begin{aligned}
S_{\mathrm{ID}}
&=\operatorname{mean}_{\mathrm{avail}}
\{S_{\mathrm{char}},S_{\mathrm{obj}},S_{\mathrm{loc}}\},\\
S_{\mathrm{OES}}
&=\operatorname{mean}_{\mathrm{avail}}
\{S_{\mathrm{OES\text{-}Tgt}},S_{\mathrm{OES\text{-}Ctrl}}\},\\
S_{\mathrm{revisit}}
&=\operatorname{mean}_{\mathrm{avail}}
\{S_{\mathrm{Edit\text{-}P}},S_{\mathrm{ID}},S_{\mathrm{OES}}\}.
\end{aligned}
\label{eq:aggregate_revisit_scores}
\end{equation}
Here, $\operatorname{mean}_{\mathrm{avail}}$ excludes non-applicable components. ID-Avg reports the macro-average of case-level $S_{\mathrm{ID}}$ and need not equal an average of the displayed identity columns when their coverage differs. Revisit score is used for repeated-revisit analysis. An aggregate is non-applicable if no component is available.

\begin{table*}[t]
\centering
\setlength{\tabcolsep}{3pt}
\resizebox{\textwidth}{!}{%
\begin{tabular}{lccccccccccccc}
\toprule
\multirow{2}{*}{Method} &
\multicolumn{3}{c}{Basic} &
\multicolumn{3}{c}{Intra-shot} &
\multicolumn{7}{c}{Cross-scene revisit} \\
\cmidrule(lr){2-4}
\cmidrule(lr){5-7}
\cmidrule(lr){8-14}
& DD$\uparrow$ & Aes.$\uparrow$ & VQA-G$\uparrow$
& VQA-S$\uparrow$ & Intra-Cons$\uparrow$ & Intra-MS$\uparrow$
& Edit-R$\uparrow$ & Edit-P$\uparrow$ & ID-Char$\uparrow$
& ID-Obj$\uparrow$ & ID-Loc$\uparrow$ & OES-Tgt$\uparrow$ & OES-Ctrl$\uparrow$ \\
\midrule
MovieAgent
& \textbf{0.810}
& \textbf{0.576}
& \textbf{0.675}
& 0.426
& 0.287
& 0.292
& \underline{0.459}
& \underline{0.511}
& \underline{0.787}
& \underline{0.605}
& 0.272
& 0.281
& 0.107 \\

StoryEngine
& 0.524
& \underline{0.566}
& 0.546
& 0.359
& \underline{0.420}
& \textbf{0.381}
& 0.414
& 0.368
& \textbf{0.799}
& 0.169
& \underline{0.873}
& \underline{0.545}
& \underline{0.601} \\

Ours
& \textbf{0.810}
& 0.558
& \underline{0.621}
& \underline{0.404}
& \textbf{0.486}
& \underline{0.319}
& \textbf{0.575}
& \textbf{0.536}
& 0.713
& \textbf{0.730}
& \textbf{0.916}
& \textbf{0.562}
& \textbf{0.893} \\
\bottomrule
\end{tabular}%
}
\caption{Basic, intra-shot, and cross-scene revisit metrics with Wan2.2 as the video model. Higher is better; the best result in each subset is shown in bold, and the second-best result is underlined.}
\label{tab:quantitative_metrics_wan}
\vspace{-1em}
\end{table*}

\section{Ablation Study}
\label{app:ablation}

\subsection{Comparison on Wan model}
\label{sec:wan}
We further evaluate the compared frameworks on \bench{} using Wan2.2~\citep{wan2025wan} as the video backbone. As shown in Tab.~\ref{tab:quantitative_metrics_wan}, \model{} achieves the highest Edit-R and Edit-P, indicating more reliable execution and retention of scene changes. Higher ID-Obj and ID-Loc scores demonstrate stronger object and spatial consistency across revisits. Improvements in both OES-Tgt and OES-Ctrl further support selective off-screen evolution while preserving states that should remain unchanged. Our method also achieves the highest Intra-Cons. These results show that the benefits of online memory maintenance and off-screen evolution extend beyond the default video backbone.

\subsection{Comparison on ST-Bench}
\label{app:st-bench}
We further evaluate \model{} on the third-party ST-Bench~\citep{zhang2025storymem} to assess generalization beyond \bench{}. Since its narratives involve relatively few explicit scene modifications, we focus on identity consistency upon revisitation. We use Minimax-H3~\citep{minimaxh3} as the video foundation model. Since Minimax-H3 does not support history memory inputs in StoryMem~\citep{zhang2025storymem}, we do not evaulate it here. 

\begin{wraptable}{r}{0.6\linewidth}
\centering
\vspace{-1em}
\resizebox{\linewidth}{!}{
\begin{tabular}{l cc cc ccc}
\toprule
 & \multicolumn{2}{c}{Basic} & \multicolumn{2}{c}{Intra} & \multicolumn{3}{c}{Revisit} \\
\cmidrule(lr){2-3} \cmidrule(lr){4-5} \cmidrule(lr){6-8}
Method & DD & Aes. & Intra-Cons & Intra-MS & ID-Char & ID-Loc & ID-Avg \\
\midrule
MovieAgent & 0.358 & \textbf{0.636} & \textbf{0.566} & \textbf{0.670} & \underline{0.633} & 0.152 & 0.333 \\
StoryEngine & \textbf{0.578} & \underline{0.634} & 0.415 & 0.483 & 0.526 & \underline{0.472} & \underline{0.488} \\
Ours & \underline{0.546} & 0.621 & \underline{0.555} & 0.629 & \textbf{0.769} & \textbf{0.672} & \textbf{0.705} \\
\bottomrule
\end{tabular}
}
\caption{\textbf{Quantitative Comparison Results on ST-Bench.}}
\vspace{-1em}
\label{tab:stbench}
\end{wraptable}

\begin{figure*}[t]
    \centering
    \includegraphics[width=\textwidth]{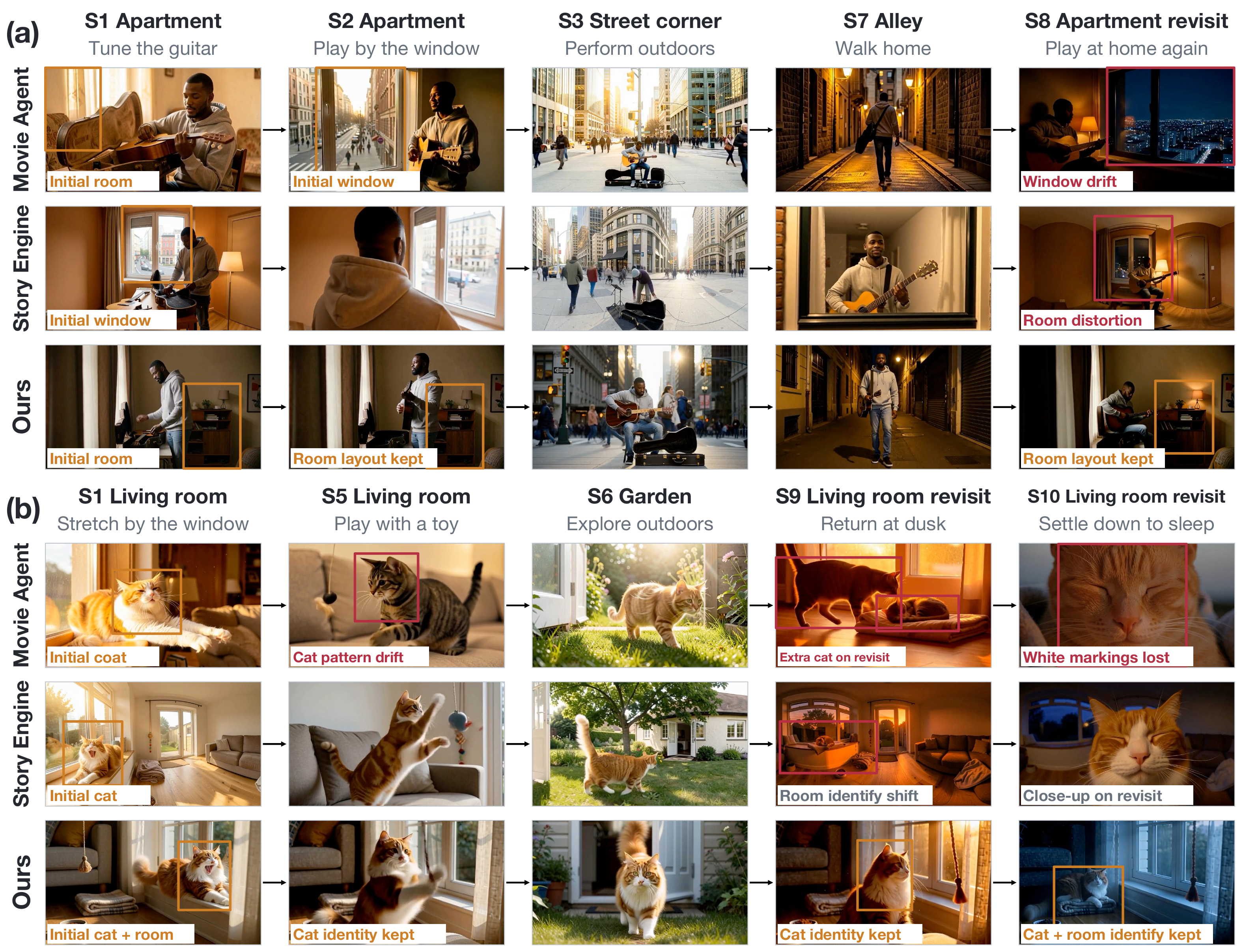}
    \caption{\textbf{Qualitative Comparison Results on ST-Bench.}}
    \label{fig:stbench}
    \vspace{-1em}
\end{figure*}

As shown in Tab.~\ref{tab:stbench}, \model{} achieves the highest ID-Char, ID-Loc, and ID-Avg scores while maintaining competitive intra-shot quality. Fig.~\ref{fig:stbench}(a) shows that \model{} preserves the apartment's furnishings and spatial configuration after intervening outdoor shots, whereas the baselines exhibit window drift or room distortion. In panel~(b), our method maintains the cat's distinctive coat markings and the living-room identity across visits, while the baselines exhibit appearance drift, an extra cat, or changes to the room configuration. Together, these results demonstrate that our online memory generalizes to third-party narratives, preserving both subject and scene identities across extended scene transitions.

\subsection{Ablation of Additional Module Designs}
In Tab.~\ref{tab:module_ablation}, we compare alternative evolution and memory designs on dynamic-scene stories in \bench{} based on Minimax-H3~\citep{minimaxh3}, Flux3-klein~\citep{bfl2026flux3image}, and Qwen3.8-27B~\citep{qwen38}.

\noindent\textbf{How off-screen evolution is rendered.}
Video rollouts achieve the strongest target evolution and edit realization. Rendering the process provides an evolved visual state from which revisitation can begin. Image editing yields weaker evolution, while text-only conditioning leaves the video model to reconcile the requested change with potentially stale visual references. Text-only evolution also reduces edit persistence, suggesting that an updated visual starting state helps retain earlier changes. Image editing achieves the highest object identity consistency, indicating a trade-off between advancing dynamic processes and preserving unrelated objects during rendering.

\noindent\textbf{Memory as text.}
Replacing scene-view updates with textual notes reduces edit persistence and object identity consistency. When visual references no longer reflect realized changes, subsequent generation can revert to earlier object states despite textual updates. Although this variant retains strong character identity, its weaker edit preservation and off-screen evolution indicate that fixed visual references are insufficient to represent an evolving world.

\noindent\textbf{Robustness module.}
Removing the robustness module degrades all reported revisitation metrics, with particularly pronounced losses in edit realization and persistence. This supports checking and repairing generated states before they are reused as conditioning. The accompanying decline in OES-Ctrl further indicates that the guard helps preserve content that should remain unchanged, while improved OES-Tgt shows that these checks also support appropriate dynamic evolution.

\noindent\textbf{Summary.}
The full framework achieves the strongest overall balance, combining reliable edit realization and persistence with the highest location consistency and off-screen evolution scores. Image-based evolution retains an advantage in object identity, suggesting a remaining trade-off between rendering dynamic processes and preserving fine object appearance.

\begin{table}[h]
\centering
\setlength{\tabcolsep}{3pt}
\resizebox{0.7\linewidth}{!}{%
\begin{tabular}{lccccccc}
\toprule
 & \multicolumn{7}{c}{Cross-scene revisit} \\
\cmidrule(lr){2-8}
Ablation & Edit-R & Edit-P & ID-Char & ID-Obj & ID-Loc & OES-Tgt & OES-Ctrl \\
\midrule
Full & \textbf{0.896} & \textbf{0.656} & \underline{0.904} & 0.766 & \textbf{0.987} & \textbf{0.625} & \textbf{0.921} \\
Memory: image $\rightarrow$ text & \underline{0.852} & 0.542 & \textbf{0.905} & 0.636 & \underline{0.980} & 0.500 & \underline{0.893} \\
Off-screen evolution: video $\rightarrow$ image & 0.806 & \textbf{0.656} & 0.845 & \textbf{0.784} & 0.967 & 0.484 & 0.844 \\
Off-screen evolution: video $\rightarrow$ text & 0.802 & \underline{0.562} & 0.890 & \underline{0.774} & 0.981 & 0.375 & 0.793 \\
w/o Robustness modules & 0.800 & 0.517 & 0.858 & 0.755 & 0.976 & \underline{0.600} & 0.876 \\
\bottomrule
\end{tabular}}
\caption{\textbf{Module ablation through alternative implementation.}}
\label{tab:module_ablation}
\end{table}

\subsection{Error Correction with the Robustness Module}
\label{sec:error_injection}

The ablation in Tab.~\ref{tab:module_ablation} shows that the robustness module improves edit realization and persistence. We use controlled error injection to test whether the module detects specific errors and limits their propagation through memory.

\noindent \textbf{Protocol.}
Each run receives one of three perturbations corresponding to the failure modes in Sec.~\ref{app:agent_robustness}. We corrupt a saved scene view by removing or recoloring an object, replace a dynamic entity's textual state with an incorrect process stage, or append an erroneous instruction to a single video prompt while keeping the original prompt for memory maintenance. We compare runs with and without the guard. At the injection visit and subsequent revisits, an MLLM checks whether the error persists in the generated video or stored memory. We also record detection, intervention, and latency.

\noindent \textbf{Results.} As shown in Tab.~\ref{tab:error_injection}, the guard reduces memory residuals for all three error types. For image corruption, the video residual drops to zero. All injected text errors are detected and acted on, reducing memory residuals while video residuals remain zero in both settings. For prompt perturbations, the memory residual drops to zero even though some errors remain visible in the output. This shows that the guard can protect the state used for subsequent generation even when a generated shot contains an error.

\begin{table}[h]
\centering
\resizebox{0.7\linewidth}{!}{
\begin{tabular}{llccccc}
\toprule
Error type & Method & Video res.\,$\downarrow$ & Memory res.\,$\downarrow$ & Det.\,$\uparrow$ & Act.\,$\uparrow$ & Latency\,$\downarrow$ \\
\midrule
\multirow{2}{*}{Image}  & w/o robustness & 0.250 & 0.417 & --    & --    & --    \\
                        & w/ robustness  & \textbf{0.000} & \textbf{0.083} & 0.750 & 0.750 & 0.00  \\
\midrule
\multirow{2}{*}{Text}   & w/o robustness & \textbf{0.000} & 0.500 & --    & --    & --    \\
                        & w/ robustness  & \textbf{0.000} & \textbf{0.167} & 1.000 & 1.000 & 0.75  \\
\midrule
\multirow{2}{*}{Prompt} & w/o robustness & 0.250 & 0.250 & --    & --    & --    \\
                        & w/ robustness  & \textbf{0.182} & \textbf{0.000} & 0.750 & 0.750 & 0.00  \\
\bottomrule
\end{tabular}
}
\caption{Error-injection robustness results.
Video/Mem res.: fraction of checkpoints where the injected error is still present in the video/memory.
Det./Act.: fraction of errors detected / acted on by the guard. Latency: scenes from injection to first detection.}
\label{tab:error_injection}
\vspace{-1em}
\end{table}

\subsection{Robustness to the Judge LLM}
\label{sec:judge_robustness}

We assess judge dependence by rescoring the same L4 videos in \bench{} with GPT-6.1-luna~\citep{achiam2023gpt} while keeping annotations and evaluation prompts fixed. As shown in Tab.~\ref{tab:judge_llm}, \model{} maintains its lead in Intra-Cons, Intra-MS, Edit-R, ID-Obj, ID-Loc, and both OES metrics. Although Edit-P and ID-Char exhibit ranking changes, the main advantages in scene-state maintenance and selective off-screen evolution remain consistent across judges. VQA-G and VQA-S require direct video input and the first-answer-token probability of ``Yes.'' The GPT used in this experiment does not accept video inputs, and its proxy does not expose token-level log probabilities. We therefore omit these scores to preserve the original scoring protocol.

\begin{table*}[h]
\centering
\resizebox{\textwidth}{!}{%
\begin{tabular}{llccccccccccccc}
\toprule
 & & \multicolumn{3}{c}{Basic} & \multicolumn{3}{c}{Intra-shot} & \multicolumn{7}{c}{Cross-scene revisit} \\
\cmidrule(lr){3-5}\cmidrule(lr){6-8}\cmidrule(lr){9-15}
Judge & Method & DD$\uparrow$ & Aes.$\uparrow$ & VQA-G$\uparrow$ & VQA-S$\uparrow$ & Intra-Cons$\uparrow$ & Intra-MS$\uparrow$ & Edit-R$\uparrow$ & Edit-P$\uparrow$ & ID-Char$\uparrow$ & ID-Obj$\uparrow$ & ID-Loc$\uparrow$ & OES-Tgt$\uparrow$ & OES-Ctrl$\uparrow$ \\
\midrule
\multirow{3}{*}{Qwen3.8-27B} 
 & MovieAgent & \underline{0.613} & \textbf{0.539} & 0.549 & \underline{0.687} & \underline{0.558} & \underline{0.570} & 0.554 & \underline{0.325} & \textbf{0.831} & 0.314 & 0.341 & 0.292 & 0.328 \\
 & StoryEngine & 0.550 & \underline{0.529} & \underline{0.660} & 0.582 & 0.467 & 0.470 & \underline{0.607} & 0.144 & 0.791 & \underline{0.694} & \underline{0.729} & \underline{0.392} & \underline{0.734} \\
 & Ours & \textbf{0.900} & 0.521 & \textbf{0.756} & \textbf{0.780} & \textbf{0.790} & \textbf{0.878} & \textbf{0.733} & \textbf{0.468} & \underline{0.819} & \textbf{0.814} & \textbf{0.954} & \textbf{0.647} & \textbf{0.901} \\
\midrule
\multirow{3}{*}{GPT} & MovieAgent & \underline{0.781} & \textbf{0.549} & -- & -- & \underline{0.687} & \underline{0.695} & \underline{0.420} & \textbf{0.801} & 0.820 & \underline{0.426} & 0.277 & \underline{0.298} & 0.106 \\
 & StoryEngine & 0.656 & \underline{0.531} & -- & -- & 0.598 & 0.598 & 0.391 & 0.276 & \underline{0.821} & 0.119 & \underline{0.825} & \underline{0.298} & \underline{0.545} \\
 & Ours & \textbf{0.974} & 0.515 & -- & -- & \textbf{0.710} & \textbf{0.824} & \textbf{0.700} & \underline{0.587} & \textbf{0.870} & \textbf{0.795} & \textbf{0.984} & \textbf{0.551} & \textbf{0.884} \\
\bottomrule
\end{tabular}}
\caption{Effect of the judge LLM on the Dynamic Scene group of \bench{}. Every metric is recomputed on the same videos with Qwen3.8-27B (Q) or GPT (G) as the judge. Best method per judge in \textbf{bold}.}
\label{tab:judge_llm}
\vspace{-1em}
\end{table*}

\section{More Qualitative Results}
\label{app:more results}
\begin{figure*}[t]
    \centering
    \includegraphics[width=\textwidth]{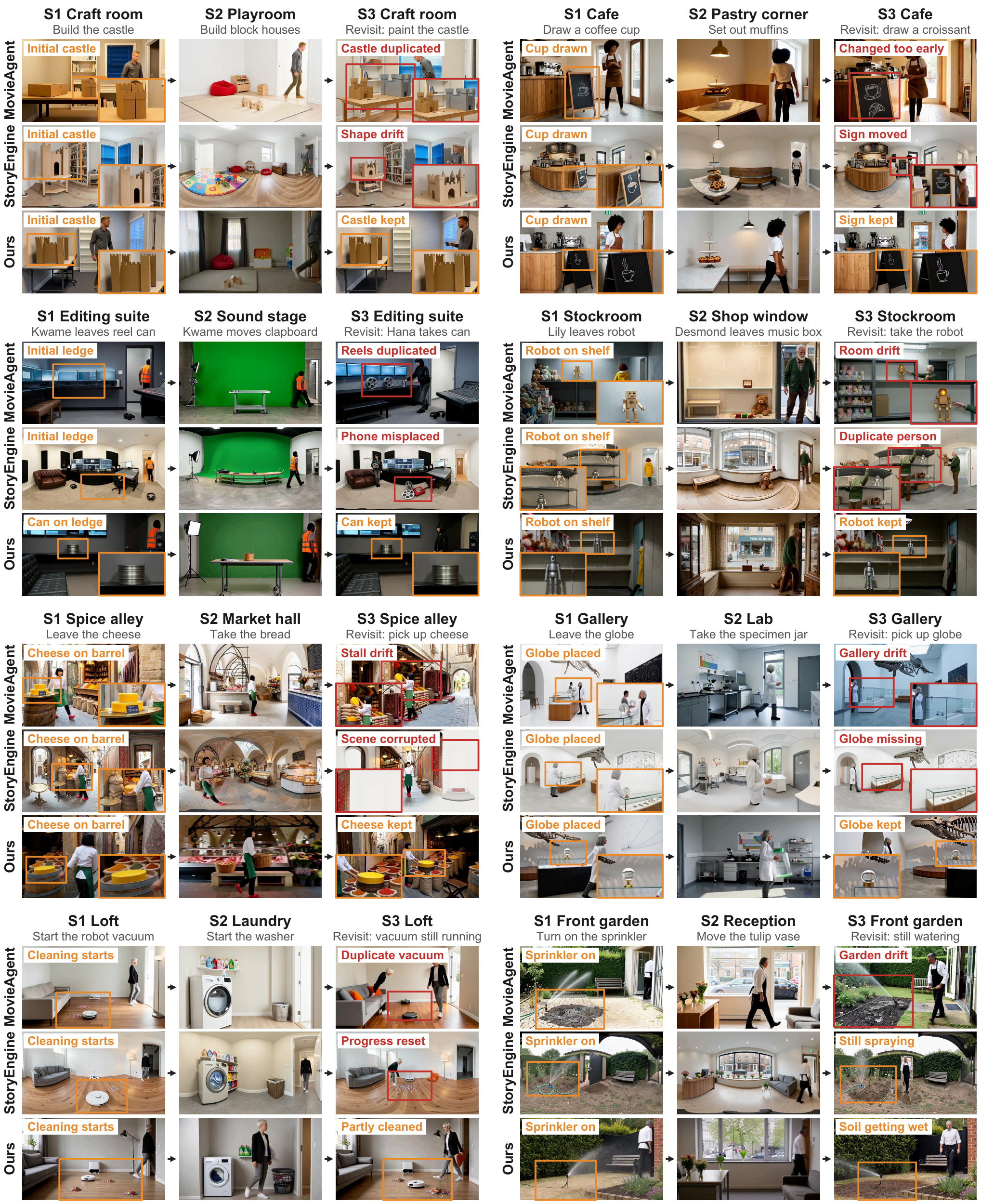}
    \caption{\textbf{More qualitative results on \bench{}.} Rows from top to bottom show the single-character, multi-character, large-scene, and dynamic-scene settings, with two stories per setting.}
    \label{fig:more_result}
\end{figure*}

Fig.~\ref{fig:more_result} shows additional comparisons with MovieAgent and StoryEngine across all four settings of Revisit-Bench. The failure modes match those discussed in the main paper: the baselines duplicate objects, carry props into the wrong scene, alter revisited layouts, or reset ongoing processes. EverMem keeps both static and dynamic states consistent across revisits.

\end{document}